\documentclass[11pt]{article}

\usepackage[margin=1in]{geometry}
\usepackage[utf8]{inputenc}
\usepackage[T1]{fontenc}
\usepackage{lmodern}
\usepackage{microtype}
\usepackage[numbers,sort&compress]{natbib}
\usepackage{amsmath,amssymb,amsthm,mathtools}
\usepackage{array}
\usepackage{booktabs}
\usepackage{graphicx}
\usepackage{enumitem}
\usepackage{xcolor}
\usepackage{placeins}
\usepackage[ruled,vlined,linesnumbered]{algorithm2e}
\usepackage{tikz}
\usetikzlibrary{arrows.meta,positioning,calc}

\definecolor{refwarm}{RGB}{176,58,20}
\definecolor{citecool}{RGB}{0,86,150}
\definecolor{urlcool}{RGB}{0,110,120}
\usepackage[colorlinks=true,linkcolor=refwarm,citecolor=citecool,urlcolor=urlcool,
  pdftitle={Alignment Modulo Prompt Baselines: Learning Best-of-k Selection from One Reward Bit},
  pdfauthor={Xiaoyu Li, Lanxin Zhao, Dai Shi, Jiaojiao Jiang, Junbin Gao, Andi Han}]{hyperref}
\usepackage[capitalize,noabbrev,nameinlink]{cleveref}

\theoremstyle{plain}
\newtheorem{theorem}{Theorem}[section]
\newtheorem{lemma}[theorem]{Lemma}
\newtheorem{proposition}[theorem]{Proposition}

\newtheorem{fact}[theorem]{Fact}

\theoremstyle{definition}

\newtheorem{example}[theorem]{Example}

\theoremstyle{remark}
\newtheorem{remark}[theorem]{Remark}

\AddToHook{env/lemma/begin}{\crefalias{theorem}{lemma}}
\AddToHook{env/proposition/begin}{\crefalias{theorem}{proposition}}
\AddToHook{env/corollary/begin}{\crefalias{theorem}{corollary}}
\AddToHook{env/fact/begin}{\crefalias{theorem}{fact}}
\AddToHook{env/definition/begin}{\crefalias{theorem}{definition}}
\AddToHook{env/example/begin}{\crefalias{theorem}{example}}
\AddToHook{env/remark/begin}{\crefalias{theorem}{remark}}

\crefname{theorem}{Theorem}{Theorems}
\crefname{lemma}{Lemma}{Lemmas}
\crefname{proposition}{Proposition}{Propositions}
\crefname{corollary}{Corollary}{Corollaries}
\crefname{definition}{Definition}{Definitions}
\crefname{remark}{Remark}{Remarks}
\crefname{example}{Example}{Examples}
\crefname{fact}{Fact}{Facts}
\crefname{section}{Section}{Sections}
\crefname{appendix}{Appendix}{Appendices}
\crefname{table}{Table}{Tables}
\crefname{figure}{Figure}{Figures}
\crefname{algocf}{Algorithm}{Algorithms}

\newenvironment{proofof}[1]{\begin{proof}[Proof of #1]}{\end{proof}}

\newcommand{\cX}{\mathcal{X}}
\newcommand{\cY}{\mathcal{Y}}
\newcommand{\cU}{\mathcal{U}}
\newcommand{\cR}{\mathcal{R}}
\newcommand{\cH}{\mathcal{H}}
\newcommand{\cF}{\mathcal{F}}
\newcommand{\cS}{\mathcal{S}}
\newcommand{\pref}{\pi_{\mathrm{ref}}}
\newcommand{\Dpair}{D_{\mathrm{pair}}}
\newcommand{\dALN}{d_{\mathrm{ALN}}}
\newcommand{\VC}{\mathrm{VC}}
\newcommand{\Pdim}{\mathrm{Pdim}}
\newcommand{\Sh}{\mathrm{Sh}}
\newcommand{\Ex}{\mathbb{E}}
\newcommand{\Prob}{\mathbb{P}}
\newcommand{\one}{\mathbf{1}}
\newcommand{\sgn}{\operatorname{sgn}}
\newcommand{\Bern}{\mathrm{Bern}}
\newcommand{\Bin}{\mathrm{Bin}}
\newcommand{\rev}[1]{\overline{#1}}
\newcommand{\Otil}{\widetilde{O}}
\newcommand{\Exc}{\mathcal{E}}

\title{Alignment Modulo Prompt Baselines:\\[2pt]Learning Best-of-$k$ Selection from One Reward Bit}

\author{%
  Xiaoyu Li\textsuperscript{1},\;
  Lanxin Zhao\textsuperscript{2},\;
  Dai Shi\textsuperscript{3},\;
  Jiaojiao Jiang\textsuperscript{1},\;
  Junbin Gao\textsuperscript{2},\;
  Andi Han\textsuperscript{2}\\[6pt]
  \normalsize \textsuperscript{1}University of New South Wales \quad \textsuperscript{2}University of Sydney \quad \textsuperscript{3}University of Cambridge\\[3pt]
  \small \texttt{\{xiaoyu.li2, jiaojiao.jiang\}@unsw.edu.au}, ~\texttt{lzha6608@uni.sydney.edu.au},\\
  \small \texttt{ds2213@cam.ac.uk}, ~\texttt{\{junbin.gao, andi.han\}@sydney.edu.au}
}
\date{}

\begin{document}

\maketitle

\begin{abstract}
Best-of-$k$ inference-time selection depends only on the relative quality of responses to the same prompt, making it invariant to arbitrary prompt-dependent additive score offsets. Yet practical post-training logs often contain just one response and one binary reward bit per prompt. Can such single-response feedback suffice to learn a selector without estimating prompt baselines or pass thresholds?

We show that it does whenever the alignment dimension $d=\dALN(\cR)$ of the binary reward class $\cR$ is finite, provided the frozen reference policy $\pref$ remains queryable for unlabeled sampling. Pairing each labeled response with one unlabeled draw from $\pref$ and randomizing presentation order yields a comparison that identifies the better response whenever the two rewards differ and behaves as an unbiased fair coin whenever they tie, while supplying no tie indicator. Under our joint shortfall criterion at fixed pass-rate threshold and target error $\varepsilon\in(0,1)$, hidden ties force a sharp statistical price: worst-case sample complexity jumps from $\Otil(d/\varepsilon)$ under two labeled responses per prompt to $\widetilde\Theta(d/\varepsilon^2)$ under single-bit logs, and unconstrained empirical risk minimization can overfit tie coins. We attain the optimal $\widetilde\Theta(d/\varepsilon^2)$ comparison rate via partial-class sample compression, prove that a round-robin Copeland tournament truncated to an active slate cap $k_0\le k$ transfers comparison accuracy to Best-of-$k$ selection while curbing large-$k$ overoptimization, and study a score-difference logistic implementation across synthetic tasks and \texttt{Qwen2.5-3B/7B-Instruct} rollouts.
\end{abstract}

\section{Introduction}\label{sec:intro}

A prompt can be difficult even when its best candidate response is sound. Pointwise reward regression from single-response logs entangles prompt difficulty with response quality, whereas Best-of-$k$ inference-time selection \citep{beirami2025theoretical,huang2025bestofn} only needs to order candidates within the same prompt. Given a prompt $X\in\cX$ and $k$ candidate responses $Y^{(1)},\dots,Y^{(k)}\sim\pref(\cdot\mid X)$ in $\cY$ drawn from a frozen reference policy $\pref$ (writing $[n]:=\{1,\dots,n\}$), any scoring rule $s:\cX\times\cY\to\mathbb R$ and prompt baseline $c:\cX\to\mathbb R$ satisfy
\begin{equation}\label{eq:invariance}
\arg\max_{j\in[k]}\,s(x,y^{(j)}) \ =\ \arg\max_{j\in[k]}\,\big[s(x,y^{(j)}) + c(x)\big].
\end{equation}
Test-time selection is invariant to prompt offsets; single-response training objectives generally are not. In user thumbs-up logs and verifiable-reward traces \citep{ethayarajh2024kto,deepseek2025r1}, each training prompt $X$ comes with \emph{one} sampled response $Y\sim\pref(\cdot\mid X)$ and one binary outcome $A=r^\star(X,Y)\in\{0,1\}$ for an unknown target reward $r^\star$ from a candidate reward class $\cR$. Similarly, scalar LLM judges drift in calibration across prompts, and pairwise arenas exhibit display-slot preferences alongside content tie-breaking \citep{zheng2023judging,wang2024fair,dubois2024length}.

To isolate the core statistical tension, consider a threshold reward class $\cR$ of the form
\begin{equation}\label{eq:running-model}
r_{w,\theta}(x,y) = \one\big\{\langle w,\phi(x,y)\rangle \ge \theta(x)\big\}, \qquad w\in\mathbb R^p,\ \ \theta:\cX\to\mathbb R,
\end{equation}
with feature map $\phi:\cX\times\cY\to\mathbb R^p$ and arbitrary prompt threshold $\theta(x)$. Even in the discrete $d$-block instance ($p=d$) where prompts $x=(j,i)\in[d]\times\mathbb N$ belong to $d$ blocks ($j\in[d]$), responses are $y\in\{-1,+1\}$ with standard basis features $\phi((j,i),y)=y e_j\in\mathbb R^d$, weights are $w\in\{-1,+1\}^d$, and $\theta(x)\in\{-2,0,+2\}$, prompts fall into three types: \emph{easy} ($\theta=-2$, both responses pass), \emph{informative} ($\theta=0$, only $y=w_j$ passes), and \emph{hard} ($\theta=+2$, both responses fail). Because each prompt can independently be easy or hard, the pointwise VC dimension is infinite ($\VC(\cR)=\infty$), and single-response regression conflates $w$ with $\theta(x)$. Within any fixed prompt $x$, however, $\theta(x)$ merely determines whether two responses tie or differ; whenever one passes and the other fails, ordering them depends only on the $d$ directional bits $w\in\{-1,+1\}^d$, captured by the finite \emph{alignment dimension} $d=\dALN(\cR)$ \citep{hanneke2026towards}. Multi-response labeled slates learn Best-of-$k$ selection whenever $d<\infty$; whether single-response logs $(X,Y,A)$ suffice without estimating $\theta(x)$ was posed as an open question by \citet[Section~6.1]{hanneke2026towards}.

\begin{figure}[t]
\centering
{\makeatletter\@ifpackageloaded{lineno}{\nolinenumbers}{}\makeatother
\resizebox{\linewidth}{!}{\begin{tikzpicture}[x=1cm,y=1cm,>={Stealth[length=5.5pt,width=4.2pt]},font=\footnotesize]
  \draw[rounded corners=3.5pt,fill=black!3,draw=black!75,line width=1.15pt] (0.0,0.32) rectangle (4.50,3.14);
  \node[font=\small\bfseries,black!90] at (2.25,2.78) {1.\ One-Bit Log + Anchor};
  \node[align=left,font=\footnotesize,black!90] at (2.25,1.88) {%
    Sample prompt $X\sim D_\cX$\\[2pt]
    Logged $Y\sim\pref(\cdot\mid X)$\\[2pt]
    Reward bit $A=r^\star(X,Y)$};
  \draw[rounded corners=2.5pt,fill=blue!7,draw=blue!70!black,line width=1.0pt] (0.28,0.52) rectangle (4.22,1.14);
  \node[font=\footnotesize\bfseries,blue!75!black] at (2.25,0.83) {Draw $Y'\sim\pref(\cdot\mid X)$};

  \draw[->,black!80,line width=1.35pt] (4.62,1.73) -- (5.68,1.73);
  \node[font=\scriptsize\bfseries,black!85,align=center] at (5.15,2.20) {random\\order};

  \draw[rounded corners=3.5pt,fill=white,draw=black!75,line width=1.15pt] (5.80,0.12) rectangle (14.95,3.34);
  \node[font=\small\bfseries,black!90] at (10.375,2.98) {2.\ Symmetrized Pair $((X,Y_1,Y_2),\,L)$ \ {\scriptsize($L{=}1$: prefer $Y_2$)}};

  \draw[rounded corners=2.5pt,fill=blue!6,draw=blue!72!black,line width=1.05pt] (6.08,1.76) rectangle (14.67,2.64);
  \node[anchor=west,font=\footnotesize\bfseries,blue!78!black] at (6.26,2.36) {Unequal rewards ($r^\star(X,Y_1)\ne r^\star(X,Y_2)$):};
  \node[anchor=west,font=\footnotesize,black!90] at (6.26,1.98) {No baseline $\theta(X)$ needed $\;\Rightarrow\;$ $L$ picks passing response};

  \draw[rounded corners=2.5pt,fill=red!4,draw=red!68!black,line width=1.05pt,dash pattern=on 3.6pt off 2.1pt] (6.08,0.34) rectangle (14.67,1.56);
  \node[anchor=west,font=\footnotesize\bfseries,red!72!black] at (6.26,1.28) {Tied rewards ($r^\star(X,Y_1)=r^\star(X,Y_2)$, both pass / fail):};
  \node[anchor=west,font=\footnotesize,black!90] at (6.26,0.92) {Fair coin $L\sim\Bern(\tfrac12)$, \textbf{no tie flag supplied}};
  \node[anchor=west,font=\footnotesize,red!72!black] at (6.26,0.56) {Worst-case rate: $\Otil(d/\varepsilon)\;\to\;\widetilde\Theta(d/\varepsilon^2)$};

  \draw[->,black!80,line width=1.35pt] (15.07,1.73) -- (15.93,1.73);

  \draw[rounded corners=3.5pt,fill=blue!4,draw=blue!70!black,line width=1.15pt] (16.05,0.32) rectangle (20.35,3.14);
  \node[font=\small\bfseries,blue!78!black] at (18.20,2.78) {3.\ Learn \& Select};
  \node[align=left,font=\footnotesize,black!90] at (18.20,1.88) {%
    Learn within-prompt\\
    comparator ($d<\infty$)\\[2pt]
    Cap test slate at $k_0\le k$};
  \draw[rounded corners=2.5pt,fill=white,draw=blue!65!black,line width=1.0pt] (16.33,0.52) rectangle (20.07,1.14);
  \node[font=\footnotesize\bfseries,blue!78!black] at (18.20,0.83) {Truncated-$k_0$ Copeland};
\end{tikzpicture}}}
\caption{\textbf{From one reward bit per prompt to Best-of-$k$ selection.} Pairing $(X,Y,A)$ with one unlabeled rollout $Y'\sim\pref(\cdot\mid X)$ and randomizing display order $((X,Y_1,Y_2),L)$ ($L=1$ preferring $Y_2$, $L=0$ preferring $Y_1$) eliminates baseline estimation: unequal-reward pairs yield exact directional preferences, whereas tied pairs become unmarked $\Bern(\tfrac12)$ fair coins that shift worst-case sample complexity from $\Otil(d/\varepsilon)$ to $\widetilde\Theta(d/\varepsilon^2)$ at target error $\varepsilon$.}
\label{fig:hero}
\end{figure}
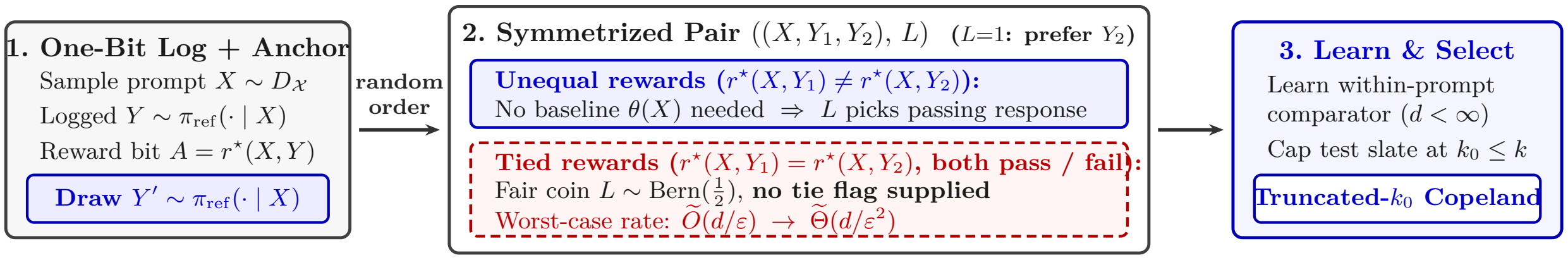

Figure~\ref{fig:hero} summarizes our answer. Whenever $\pref$ remains queryable for unlabeled rollouts, drawing \emph{one} independent anchor $Y'\sim\pref(\cdot\mid X)$ per logged prompt and randomizing the presentation order of $(Y,Y')$ converts $(X,Y,A)$ directly into a within-prompt comparison. Whenever one response passes and the other fails, $L$ identifies the passing response deterministically without knowing $\theta(X)$; whenever both pass or both fail, randomizing order produces an exact $\Bern(\tfrac12)$ fair coin.

The catch is that \emph{no tie indicator is supplied to the learner} (and ties dominate real LLM rollouts, accounting for $91.0\%$ of natural training pairs on $7$B MATH-500). In the $d$-block example above, if an informative fraction $\rho=\Theta(\varepsilon)$ of prompts per block has $\theta=0$ while $1-\rho$ are easy or hard ties, two labeled responses reveal strict pairs and identify all $d$ signs in $\Otil(d/\varepsilon)$ prompts, whereas single-bit logs dilute each block into $\Bern(\tfrac12\pm\Theta(\varepsilon))$ coins requiring $\Omega(d/\varepsilon^2)$ prompts under our joint shortfall criterion (which allows low-coverage prompts while implying the all-prompt coverage guarantee of \citet{hanneke2026towards} whenever pass rates are bounded below almost surely). Moreover, unconstrained partial-class ERM can overfit hidden tie coins. Overcoming unmarked ties requires capacity-controlled comparison learning paired with a truncated tournament:
\begin{itemize}[leftmargin=1.5em,nosep]
\item \textbf{The statistical price of hidden ties (\cref{sec:pathology}):} We reduce single-bit supervision to an exact within-prompt comparison identity and prove (\cref{thm:pathology}) that under joint $\gamma$-shortfall, hiding tie indicators increases worst-case sample complexity on $\dALN(\cR)=d$ classes from $\Otil(d/\varepsilon)$ (two labeled responses) to $\Omega(d/\varepsilon^2)$ (one labeled response, even with unlimited unlabeled rollouts).
\item \textbf{Minimax learning up to indifference (\cref{sec:upgrade}):} Whenever $d=\dALN(\cR)<\infty$, partial-class compression with holdout validation learns strict comparisons at the $\widetilde\Theta(d/\varepsilon^2)$ worst-case rate without margin assumptions (\cref{thm:indifference}).
\item \textbf{Truncated Copeland selection and score-difference training (\cref{sec:upgrade,sec:experiments}):} On prompts where $\pref$ has pass rate at least $\gamma\in(0,1)$, running a round-robin Copeland win-count tournament on the first $k_0=\Theta(\gamma^{-1}\log(1/\varepsilon))$ test candidates transfers comparison accuracy to coverage-free selection while preventing large-$k$ overoptimization (\cref{thm:universality}). Parameterizing comparators via score differences $s_\vartheta(x,y_2)-s_\vartheta(x,y_1)$ yields a practical unlabeled-anchor pairing objective (\cref{alg:uap}) evaluated on synthetic tasks and \texttt{Qwen2.5-3B/7B-Instruct} rollouts.
\end{itemize}

\paragraph{Related work.}
Best-of-$k$ guarantees have been studied under known rewards \citep{beirami2025theoretical}, pre-estimated scalar rewards under global coverage \citep{huang2025bestofn}, and multi-response labeled slates \citep{hanneke2026towards}. In alignment practice, paired preference methods such as DPO \citep{rafailov2023dpo} require pairwise preference annotations on two responses per prompt, whereas unpaired binary objectives such as KTO \citep{ethayarajh2024kto} rely on a global scalar reference point rather than within-prompt pairing. Unlike active bandit queries \citep{hanneke2026bandit} or multi-valid-label supervision \citep{joshi2025learning,pour2026multiple}, we study passive single-response logs augmented only by unlabeled draws from $\pref$. Technically, we combine partial-class sample compression \citep{alon2022partial,david2016supervised,hopkins2022realizable} in a zero-margin tie regime where completion VC dimensions may diverge \citep{bourneuf2026ramsey} and Massart noise conditions \citep{avital2026massart} fail, together with order symmetrization \citep{davidson1977extending,menon2015learning} and tournament win-count bounds \citep{coppersmith2006ordering,balcan2008robust}.

\section{Learning from One Reward Bit}\label{sec:pathology}

\paragraph{Setup and notation.}
Let $\cX$ be a prompt space, $\cY$ a response space, $\cR\subseteq\{0,1\}^{\cX\times\cY}$ a binary reward class (\cref{app:real} treats real-valued rewards $[0,1]$), $r^\star\in\cR$ the unknown target reward, $D_\cX$ a prompt distribution, and $\pref(\cdot\mid x)$ a frozen reference policy queryable for unlabeled responses. Throughout, $\Bern(q)$ and $\Bin(n,q)$ denote Bernoulli and binomial laws with success probability $q\in[0,1]$, $\log$ denotes the natural logarithm, and $\Otil(\cdot)$ hides polylogarithmic factors in $d,m,1/\varepsilon,1/\delta,1/\gamma$.
\begin{itemize}[leftmargin=1.5em,nosep]
\item \textbf{Training:} The learner observes $m$ i.i.d.\ single-response triples $(X_i,Y_i,A_i)$ with $X_i\sim D_\cX$ (prompts may repeat according to $D_\cX$), $Y_i\sim\pref(\cdot\mid X_i)$, and binary reward $A_i=r^\star(X_i,Y_i)\in\{0,1\}$.
\item \textbf{Selection:} At test time, given $X\sim D_\cX$ and $k$ i.i.d.\ candidates $Y^{(1:k)}=(Y^{(1)},\dots,Y^{(k)})\sim\pref(\cdot\mid X)^k$, the learned selector outputs an index $\widehat J\in[k]$.
\item \textbf{Performance:} Write $p(x):=\pref(r^\star(x,Y)=1\mid x)$ for $\pref$'s pass probability at prompt $x$. For a pass-rate threshold $\gamma\in(0,1)$ and confidence parameter $\delta\in(0,1)$, we measure test failure on $\gamma$-passable prompts (conditioned on the training log and learner randomness) via \emph{$\gamma$-shortfall}:
\begin{equation}\label{eq:shortfall}
\Sh_\gamma := \Prob\big(p(X)\ge\gamma,\ r^\star(X,Y^{(\widehat J)})=0\big).
\end{equation}
\end{itemize}

\paragraph{One bit becomes a comparison.}
Let $\cU:=\cX\times\cY\times\cY$ denote ordered response pairs $u=(x,y_1,y_2)$ with reward gap $\Delta_r(u):=r(x,y_2)-r(x,y_1)\in\{-1,0,+1\}$, and let $\Dpair$ denote the distribution of $(X,Y_1,Y_2)$ under $X\sim D_\cX$ and $Y_1,Y_2\stackrel{\mathrm{i.i.d.}}{\sim}\pref(\cdot\mid X)$. Given a single-bit log entry $(X,Y,A)$, draw one independent unlabeled anchor $Y'\sim\pref(\cdot\mid X)$ and an independent fair coin $Z\sim\Bern(\tfrac12)$, setting
\begin{equation}\label{eq:uap-pair}
(U,L) := \begin{cases}
\big((X,Y,Y'),\ 1-A\big), & \text{if }Z=0,\\[2pt]
\big((X,Y',Y),\ A\big), & \text{if }Z=1,
\end{cases}
\end{equation}
where $L=1$ indicates preference for the second response. Because $Y$ and $Y'$ are exchangeable given $X$, $U$ has marginal $\Dpair$, and conditioning on $U=u=(x,y_1,y_2)$ averages the two branches equally:
\begin{equation}\label{eq:core-identity}
\Prob(L=1\mid U=u) = \tfrac12\big[1-r^\star(x,y_1)\big] + \tfrac12 r^\star(x,y_2) = \tfrac12 + \tfrac12\Delta_{r^\star}(u),
\quad\text{so}\quad
\Ex[2L-1\mid U] = \Delta_{r^\star}(U).
\end{equation}

\begin{table}[t]
\centering
\caption{\textbf{Conditional law of an order-symmetrized single-bit pair $(U,L)$} at $U=(x,y_1,y_2)$ (\eqref{eq:uap-pair}--\eqref{eq:core-identity}). Unequal-reward pairs recover deterministic preferences; tied pairs collapse to unmarked fair coins.}\label{tab:truth}
\footnotesize
\setlength{\tabcolsep}{3.4pt}
\renewcommand{\arraystretch}{1.06}
\begin{tabular}{@{}ccccc@{}}
\toprule
First response $r^\star(x,y_1)$ & Second response $r^\star(x,y_2)$ & Gap $\Delta_{r^\star}(U)$ & $\Prob(L=1\mid U)$ & Observation type \\
\midrule
$0$ (fail) & $1$ (pass) & $+1$ & $1$ & Strict comparison ($y_2 \succ y_1$) \\
$1$ (pass) & $0$ (fail) & $-1$ & $0$ & Strict comparison ($y_1 \succ y_2$) \\
$1$ (pass) & $1$ (pass) & $0$ & $1/2$ & Unmarked both-pass tie \\
$0$ (fail) & $0$ (fail) & $0$ & $1/2$ & Unmarked both-fail tie \\
\bottomrule
\end{tabular}
\end{table}

Table~\ref{tab:truth} makes the reduction transparent: without estimating prompt thresholds, \eqref{eq:core-identity} yields noiseless directional labels on strict pairs and $\Bern(\tfrac12)$ coins on tied pairs. The same order randomization extends to other weak signals: for an uncalibrated scalar judge $A\in[0,1]$ with prompt-dependent conditional mean $\varphi_x(r^\star(x,y))$, soft targets $L\in\{1-A,A\}$ in \eqref{eq:uap-pair} satisfy $\Ex[2L-1\mid U]=\varphi_x(r^\star(x,y_2))-\varphi_x(r^\star(x,y_1))$ (matching $\tfrac12$ in conditional mean on ties), and randomizing display order in a slot-biased pairwise arena cancels symmetric position preferences in expectation while retaining antisymmetric content tie-breakers such as verbosity (\cref{app:feedback}, \cref{tab:catalogue}).

\paragraph{Quotient ordering and comparison risk.}
To formalize comparison learning without prompt baselines, each reward $r\in\cR$ induces a partial ordering $g_r:\cU\to\{0,1,\star\}$ that retains strict within-prompt preferences and collapses both easy and hard ties into a single indifference symbol $\star$:
\begin{equation}\label{eq:quotient-op}
g_r(u) = 1\ \text{ if }\Delta_r(u)>0,\qquad g_r(u) = 0\ \text{ if }\Delta_r(u)<0,\qquad g_r(u) = \star\ \text{ if }\Delta_r(u)=0.
\end{equation}
Following \citet{alon2022partial} and \citet{hanneke2026towards}, a partial class $\cH\subseteq\{0,1,\star\}^{\cU}$ shatters $u_1,\dots,u_n\in\cU$ if every binary pattern in $\{0,1\}^n$ is realized by $(h(u_1),\dots,h(u_n))$ for some $h\in\cH$ (where $\star$ realizes neither $0$ nor $1$); the largest shattered $n$ is $\VC(\cH)$, and the \emph{alignment dimension} of $\cR$ is $d=\dALN(\cR):=\VC(\{g_r:r\in\cR\})$ (when $d=0$, a single fixed comparator orders all strict pairs with $m=0$, so we henceforth take $d\ge 1$). For any total comparator $f:\cU\to\{0,1\}$, define its strict-pair misordering error $e(f):=\Prob_{U\sim\Dpair}(g_{r^\star}(U)\ne\star,\ f(U)\ne g_{r^\star}(U))$. Conditioning on whether $\Delta_{r^\star}(U)=0$ or $\Delta_{r^\star}(U)\ne 0$ in \eqref{eq:core-identity}, $0\text{--}1$ prediction risk against $L$ decomposes into a tie floor plus $e(f)$:
\begin{equation}\label{eq:risk-id}
\Prob\big(f(U)\ne L\big) \ =\ \tfrac12\,\Prob\big(\Delta_{r^\star}(U)=0\big) + e(f).
\end{equation}
Identity \eqref{eq:risk-id} is a double-edged sword: for any fixed total comparator $f$, every tied pair incurs expected loss $\tfrac12$ regardless of how $f(U)$ breaks the tie, so population $0\text{--}1$ risk orders comparators identically to $e(f)$; in finite samples without tie flags, however, tie coins inject zero-margin noise that alters the minimax convergence rate while preserving the finite-$d$ learnability boundary.

\begin{theorem}[The statistical price of hidden ties]\label{thm:pathology}
For every integer $d\ge 1$, the discrete $d$-block threshold class \eqref{eq:running-model} satisfies $\VC(\cR)=\infty$ and $\dALN(\cR)=d$. At pass-rate threshold $\gamma=\tfrac12$, for all $\varepsilon\in(0,1/128]$:
\begin{enumerate}[label=(\alph*),leftmargin=*,nosep]
\item \emph{(Revealed ties: two labeled responses)} If each training prompt reveals rewards on two conditional i.i.d.\ responses $Y_1,Y_2\sim\pref(\cdot\mid X)$, then for every $k\ge\lceil 2\log(2/\varepsilon)\rceil$, $m=\Otil(d/\varepsilon)$ prompts achieve $\Prob(\Sh_{1/2}\le\varepsilon)\ge 0.99$.
\item \emph{(Hidden ties: one labeled response)} Under single-bit logs $(X,Y,A)$, even if the learner queries arbitrarily many adaptive unlabeled rollouts from $\pref$, for every test slate size $k\ge 2$ and every selector using $m\le d/(2^{14}\varepsilon^2)$ training prompts, there exists an environment on which $\Prob(\Sh_{1/2}>\varepsilon)\ge 1/33$.
\end{enumerate}
\end{theorem}

\begin{remark}[Biased-coin dilution and why naive ERM fails]\label{rem:pathology}
In the three-prompt block model of \cref{sec:intro} with $Y\sim\mathrm{Unif}(\{-1,+1\})$, suppose informative prompts ($\theta=0$) have probability $\rho=32\varepsilon$ while the remaining $1-\rho$ prompts are equally easy ($\theta=-2$) or hard ($\theta=+2$) across a large prompt pool. The signed statistic $B:=Y(2A-1)\in\{-1,+1\}$ equals $w_j$ on informative prompts and an independent fair coin on easy/hard mixtures, giving $\Prob(B=w_j\mid \text{block }j)=\tfrac12+\tfrac{\rho}{2}$: distinguishing $w_j=\pm 1$ across $d$ blocks requires $\Omega(d/\rho^2)=\Omega(d/\varepsilon^2)$ bits, whereas two labeled responses reveal strict pairs directly (whenever $Y_1\ne Y_2$ on an informative prompt) and solve all blocks in $\Otil(d/\rho)=\Otil(d/\varepsilon)$ draws (\cref{app:pathology}). Unmarked ties also break naive empirical risk shortcuts on partial classes: on a separate $\VC(\cH)=1$ construction (\cref{prop:erm-fail}), constant star completions inflate VC dimension to $\infty$, and minimizing the unbiased tie loss $\ell(h(u),L):=\one\{h(u)\ne\star,\ h(u)\ne L\}+\tfrac12\one\{h(u)=\star\}$ lets hypotheses predict $1$ where tie coins land $L_i=1$ (loss $0$) and $\star$ where $L_i=0$ (loss $\tfrac12$), cutting empirical risk below the ground truth while failing on strict pairs.
\end{remark}

\section{Learning Comparisons and Selecting Candidates}\label{sec:upgrade}

No tie flag marks which rows of \cref{tab:truth} are fair coins. Can a learner nevertheless recover strict comparisons at the optimal rate and convert them into reliable Best-of-$k$ selection?

\subsection{Learning Without Observing Ties}\label{sec:learn-indiff}

Because $\Prob(L=1\mid U)=\tfrac12$ on ties has zero margin and total completions of $\{g_r:r\in\cR\}$ can have infinite VC dimension (\cref{rem:pathology}), neither Massart-noise bounds nor direct ERM applies. Instead, we generate a small data-dependent pool of total comparators by enumerating short partial-class compression messages on half the sample, then select among them using held-out $0\text{--}1$ risk via \eqref{eq:risk-id}.

\begin{theorem}[Learning comparisons up to indifference]\label{thm:indifference}
Suppose $1\le d=\dALN(\cR)<\infty$. For any $m\ge 2$ and $\delta\in(0,1)$, from $m$ i.i.d.\ single-bit observations $(X_i,Y_i,A_i)$ paired with one unlabeled rollout each via \eqref{eq:uap-pair}, Compress-and-Validate (\cref{alg:cv}, \cref{app:indifference}) returns a total comparator $\widehat f:\cU\to\{0,1\}$ satisfying, with probability at least $1-\delta$,
\begin{equation}\label{eq:indiff-rate}
e(\widehat f) \ \le\ \Otil\!\left(\sqrt{\frac{d+\log(1/\delta)}{m}}\right).
\end{equation}
This bound matches the worst-class single-bit lower bound $\Omega(\min\{1,\sqrt{(d+\log(1/\delta))/m}\})$ up to logarithmic factors (\cref{app:pathology}).
\end{theorem}

\begin{remark}[Why hidden ties do not block compression]\label{rem:compression-sketch}
Split the $m$ symmetrized pairs into $S_1$ ($m_1=\lfloor m/2\rfloor$) and $S_2$ ($m_2=m-m_1$). By partial-class compression \citep{alon2022partial}, $\{g_r:r\in\cR\}$ admits a reconstruction map $\mathsf{rec}$ using at most $\ell=\Otil(d\log m_1)$ indexed examples from $S_1$ and side bits, forming a candidate pool $\cF(S_1)$ of size $\le N_{\mathrm{msg}}+1=(m_1+1)^\ell 2^{\ell+1}+1$. Conditioned on the chosen message indices, any reconstructed $f$ with $e(f)>t$ fits all remaining strict pairs in $S_1$ with probability $\le(1-t)^{m_1-\ell}\le e^{-(m_1-\ell)t}$. Compressing the unobserved strict subsample in $S_1$ places a strict-consistent $f_{\mathrm{good}}\in\cF(S_1)$ with $e(f_{\mathrm{good}})=\Otil((\log N_{\mathrm{msg}}+\log\tfrac1\delta)/m)$ (probability $1-\delta/2$). By \eqref{eq:risk-id}, hidden ties add the same constant $\tfrac12\Prob(\Delta_{r^\star}=0)$ to every $f\in\cF(S_1)$, so holdout $0\text{--}1$ selection on $S_2$ (probability $1-\delta/2$) yields \eqref{eq:indiff-rate} (\cref{thm:app-general-indiff}).
\end{remark}

\subsection{From Pairwise Comparisons to Best-of-\texorpdfstring{$k$}{k} Selection}\label{sec:copeland}

Requiring a total comparator $f:\cU\to\{0,1\}$ to order every one of the $\binom{k}{2}$ pairs on a test $k$-slate would multiply error by $O(k^2)$ and expose large slates to rare ``deceptive hub'' responses that beat good candidates through isolated comparator blind spots. Instead, we restrict to the \emph{first} $k_0\in\{2,\dots,k\}$ i.i.d.\ candidates, compute round-robin Copeland win counts
\begin{equation}\label{eq:copeland}
W_j(f) := \sum_{1\le i<j}\one\{f(X,Y^{(i)},Y^{(j)})=1\} + \sum_{j<i\le k_0}\one\{f(X,Y^{(j)},Y^{(i)})=0\}, \qquad j\in[k_0],
\end{equation}
and select $\widehat J := \min\arg\max_{j\in[k_0]} W_j(f)$.

\begin{theorem}[Truncated Copeland selection]\label{thm:universality}
For any total comparator $f:\cU\to\{0,1\}$ independent of the test slate, any $\gamma\in(0,1)$, and any active tournament size $2\le k_0\le k$, the truncated Copeland selector \eqref{eq:copeland} satisfies
\begin{equation}\label{eq:transfer}
\Sh_\gamma \ \le\ \underbrace{(1-\gamma)^{k_0}}_{\text{no passing draw in }[k_0]} + \underbrace{\frac{k_0}{\gamma}\,e(f)}_{\text{comparison errors}},
\end{equation}
and the excess multiplier $k_0/\gamma$ is worst-case tight up to constants when $k_0\gamma\ge 2$ (\cref{rem:transfer}). Consequently, setting $k_\star(\gamma,\varepsilon):=\max\{2,\lceil\gamma^{-1}\log(2/\varepsilon)\rceil\}$ and $k_0=\min\{k,k_\star(\gamma,\varepsilon)\}$, combining \eqref{eq:transfer} with \cref{thm:indifference} achieves $\Prob(\Sh_\gamma\le\varepsilon)\ge 1-\delta$ for all $k\ge k_\star(\gamma,\varepsilon)$ from
\begin{equation}\label{eq:sample-bound}
m = \Otil\!\left(\frac{d+\log(1/\delta)}{\gamma^4\varepsilon^2}\right)
\end{equation}
single-bit logs; conversely, if $\dALN(\cR)=\infty$, no learner achieves distribution-free vanishing $\Sh_{1/2}$ at any finite budget $(m,k)$, even with multi-response annotations and unlimited unlabeled draws from $\pref$.
\end{theorem}

\begin{remark}[Win-count amortization and general feedback universality]\label{rem:universality}
If $G\ge 1$ among the $k_0$ active candidates have reward $1$, the good group wins all $\binom{G}{2}$ internal matches, so a bad candidate can tie or exceed the good group's average win count only if the total number $M$ of misordered good--bad pairs satisfies $M\ge\lceil G/2\rceil$ (\cref{lem:certificate}). Conditioning on a misordered pair leaves $G-1\sim\Bin(k_0-2,p(x))$, whose inverse expectation $\Ex[1/G]\le 1/((k_0-1)p(x))$ cancels one factor of $k_0$ from $\binom{k_0}{2}$ to yield $(k_0/\gamma)e(f)$, while truncating to the first $k_0$ i.i.d.\ candidates caps large-$k$ hub overoptimization (\cref{rem:transfer}). \Cref{app:feedback,app:universality} extend \eqref{eq:sample-bound} to every uniformly faithful local supervision format whose symmetrized expectation preserves strict reward order with uniform margin $\beta\in(0,1]$ (paying $\beta^{-2}$), and \cref{app:real} extends \eqref{eq:transfer}--\eqref{eq:sample-bound} to real-valued $[0,1]$ rewards via scale-sensitive semiorders.
\end{remark}

\subsection{Practical Score-Difference Learning}\label{sec:practical}

Compress-and-Validate establishes the distribution-free guarantee in \cref{thm:indifference}. For differentiable training with linear or neural reward backbones, we parameterize a scoring family $\cS=\{s_\vartheta:\cX\times\cY\to\mathbb R\}$ ($\vartheta\in\mathbb R^p$) with finite difference pseudo-dimension $d_\cS=\Pdim(\{\Delta s_\vartheta\})$ ($\Delta s_\vartheta(x,y_1,y_2):=s_\vartheta(x,y_2)-s_\vartheta(x,y_1)$) and define the strict score-difference comparator $f_s(x,y_1,y_2):=\one\{\Delta s(x,y_1,y_2)>0\}$ (breaking ties in favor of the first response). Working on differences cancels additive prompt offsets $c(x)$ algebraically as in \eqref{eq:invariance} and eliminates the $\star$-abstention degree of freedom of partial-loss ERM: whenever $\cS$ contains a score $s^\star$ strictly order-consistent with $r^\star$, the total comparator class $\{f_s:s\in\cS\}$ has VC dimension at most $d_\cS$ and achieves $\Otil(\sqrt{(d_\cS+\log(1/\delta))/m})$ strict error directly via empirical minimization without compression enumeration (\cref{prop:score-vc}). With logistic sigmoid $\sigma(z):=(1+e^{-z})^{-1}$ and $\ell_2$ penalty $\lambda\ge 0$, we optimize the \emph{Unlabeled-Anchor Pairing} (\textbf{Quotient UAP}) objective on symmetrized pairs $((U_i,L_i))_{i=1}^m$:
\begin{equation}\label{eq:uap-loss}
\widehat{\mathcal L}_{\mathrm{UAP}}(\vartheta) := \frac{1}{m}\sum_{i=1}^m \Big[\log\!\big(1+\exp(\Delta s_\vartheta(U_i))\big) - L_i\,\Delta s_\vartheta(U_i)\Big] + \frac{\lambda}{2}\|\vartheta\|_2^2.
\end{equation}
Denoting the unregularized population logistic risk by $\mathcal L_{\mathrm{UAP}}(s):=\Ex[\log(1+e^{\Delta s(U)})-L\,\Delta s(U)]$ and the unconstrained pairwise Bayes infimum by $\mathcal L_{\mathrm{UAP}}^\star:=\Prob(\Delta_{r^\star}(U)=0)\log 2$, single-bit pairs satisfy the direct surrogate calibration bound
\begin{equation}\label{eq:log2-calibration}
e(f_s) \ \le\ \frac{\mathcal L_{\mathrm{UAP}}(s) - \mathcal L_{\mathrm{UAP}}^\star}{\log 2}.
\end{equation}
Indeed, on tied pairs conditional risk is at least $\log 2$, while on strict pairs $L=g_{r^\star}(U)\in\{0,1\}$ is deterministic so every classification error $f_s(U)\ne g_{r^\star}(U)$ implies a nonpositive signed margin $(2L-1)\Delta s(U)\le 0$ and incurs logistic loss at least $\log 2$ (controlling $e(f_s)$ up to approximation, estimation, and optimization excess risk; \cref{prop:uap-calibration}). \Cref{alg:uap} summarizes the complete procedure.

\begin{algorithm}[t]
\DontPrintSemicolon
\footnotesize
\caption{Quotient UAP Training and Truncated-$k_0$ Copeland Selection}\label{alg:uap}
\KwIn{Logs $\{(X_i,Y_i,A_i)\}_{i=1}^m$ ($A_i\in\{0,1\}$ or $[0,1]$), policy $\pref$, score family $s_\vartheta$, penalty $\lambda$, test $(X,Y^{(1:k)})$, cap $k_0$}
\KwOut{Trained parameter $\widehat\vartheta$ and selected response $Y^{(\widehat J)}$}
\For{$i = 1,\dots,m$}{
  Sample one unlabeled anchor $Y_i'\sim\pref(\cdot\mid X_i)$ and set $(Y_{i,1},Y_{i,2},L_i)\leftarrow(Y_i,Y_i',1-A_i)$\;
  With probability $\tfrac12$, swap $(Y_{i,1},Y_{i,2})\leftarrow(Y_{i,2},Y_{i,1})$ and replace $L_i\leftarrow 1-L_i$\;
}
Compute an (approximate) minimizer $\widehat\vartheta$ of $\widehat{\mathcal L}_{\mathrm{UAP}}(\vartheta)$ in \eqref{eq:uap-loss} on $U_i=(X_i,Y_{i,1},Y_{i,2})$\;
Set active slate size $K\leftarrow\min\{k,k_0\}$ and initialize win counts $W_1,\dots,W_K\leftarrow 0$\;
\For{$1\le i<j\le K$}{
  Award $+1$ to $W_j$ if $s_{\widehat\vartheta}(X,Y^{(j)}) > s_{\widehat\vartheta}(X,Y^{(i)})$, else award $+1$ to $W_i$\;
}
\Return $(\widehat\vartheta,\ Y^{(\widehat J)})$ where $\widehat J = \min\arg\max_{j\in[K]} W_j$\;
\end{algorithm}

Two algebraic simplifications hold in \cref{alg:uap}. First, because $\log(1+e^z)-Lz=\log(1+e^{-z})-(1-L)(-z)$, an antisymmetric score difference $\Delta s_\vartheta(\rev u)=-\Delta s_\vartheta(u)$ has identical per-sample loss on both branches of line~3 (whereas non-antisymmetric pairwise architectures require order randomization or two-branch averaging to cancel slot bias). Second, under strict $>$ comparison in line~7 (breaking ties toward earlier indices $i<j$), the tournament winner $\widehat J=\min\arg\max_{j\in[K]} W_j$ coincides identically with $\min\arg\max_{j\in[K]} s_{\widehat\vartheta}(X,Y^{(j)})$ using $K$ score evaluations on the \emph{first} $K=\min\{k,k_0\}$ i.i.d.\ candidates.

\section{Experiments}\label{sec:experiments}

We organize our empirical study around three questions: how hidden ties and slate truncation behave in controlled synthetic benchmarks (\cref{sec:exp-layer1}), when within-prompt quotient pairing helps on open-weight $3$B and $7$B LLM rollouts (\cref{sec:exp-layer2}), and which annotation biases survive order symmetrization (\cref{sec:exp-layer3}). Experimental protocols and numerical tables appear in \cref{app:experiments}.

\subsection{Controlled Verification of Hidden-Tie Scaling and Truncation}\label{sec:exp-layer1}

\begin{figure}[t]
\centering
\includegraphics[width=\linewidth]{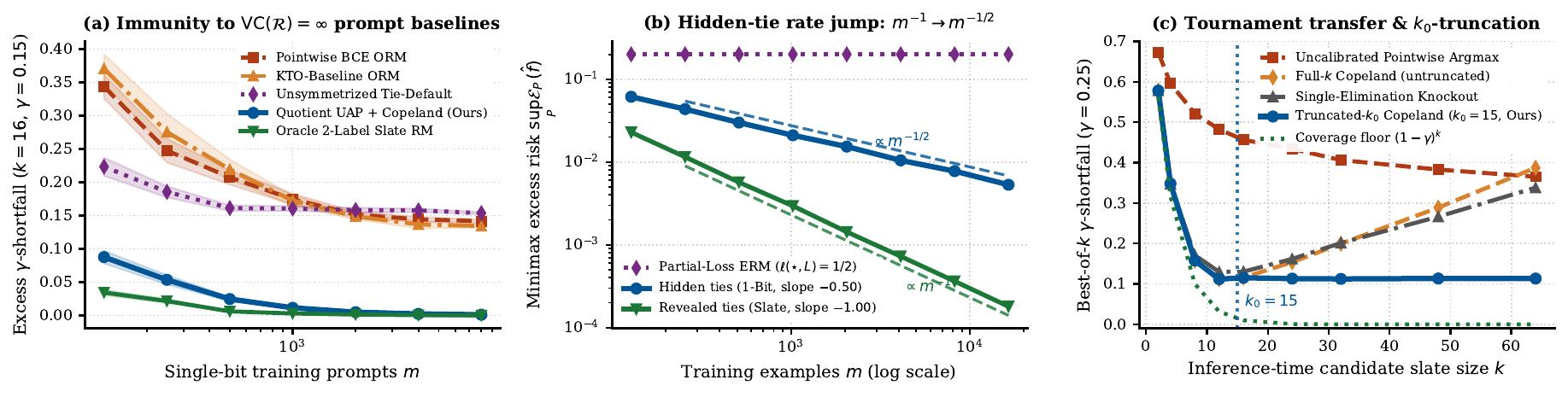}
\caption{\textbf{Controlled synthetic benchmarks.} \textbf{(a)} Prompt-shift stress test ($d=16,k=16,\gamma=0.15$, mean $\pm$ s.e.\ over $16$ seeds): Pointwise BCE, KTO-style ORM, and unsymmetrized pairing plateau above $0.13$ excess shortfall over the test-set oracle, while single-bit Quotient UAP reaches $0.0011$. \textbf{(b)} Block-sign minimax excess risk ($d=16$, $400$ trials across a $40$-point $\zeta$-grid; slopes fitted for $m\ge 256$) decays with log-log slope $-1.00$ ($-0.999$, revealed ties) vs.\ $-0.50$ ($-0.500$, hidden ties), while the \cref{prop:erm-fail} Partial-Loss ERM construction ($\star\mapsto 1$) stalls at $0.20$. \textbf{(c)} With $1\%$ deceptive hub candidates ($\gamma=0.25$, $25{,}000$ slates), Full-$k$ Copeland and Knockout degrade past $k=12$, whereas Truncated-$k_0$ Copeland ($k_0=15$) stays near $0.113$ across tested $k\ge 16$.}
\label{fig:layer1}
\end{figure}

Figure~\ref{fig:layer1} probes each theoretical mechanism in turn. In \cref{fig:layer1}a, when harder prompts in \eqref{eq:running-model} carry positive feature shifts along the true direction, single-response Pointwise BCE and KTO-style baselines conflate prompt difficulty with response quality and plateau above $0.13$ excess shortfall, whereas pairing the same single bit with one unlabeled rollout in \cref{alg:uap} subtracts prompt shifts before loss evaluation ($0.0011$ at $m=8{,}000$ vs.\ $0.0002$ for two-label paired). In \cref{fig:layer1}b, simulating the $d=16$ block-sign problem confirms the $m^{-1}\to m^{-1/2}$ minimax rate separation between revealed and hidden ties alongside the tie-overfitting failure of unconstrained partial-loss ERM (\cref{prop:erm-fail}). In \cref{fig:layer1}c, a $1\%$ population of deceptive bad ``hub'' candidates causes untruncated Full-$k$ Copeland and Single-Elimination Knockout to rebound sharply at large $k$, whereas truncating to the first $k_0=15$ candidates keeps shortfall near $0.113$ for all tested $k\ge 16$ while cutting pairwise comparisons at $k=64$ by $19.2\times$ ($2{,}016$ vs.\ $105$).

\subsection{LLM \texorpdfstring{Best-of-$k$}{Best-of-k} Selection Across \texorpdfstring{$3$B and $7$B}{3B and 7B} Scales}\label{sec:exp-layer2}

\begin{table}[t]
\centering
\caption{\textbf{Best-of-$k$ evaluation on {\mdseries\texttt{Qwen2.5-3B-Instruct}} and {\mdseries\texttt{Qwen2.5-7B-Instruct}} rollouts.} \textbf{Panel A:} verifiable math accuracy ($\%$, selecting from the first $k_0=14$ of $k=16$ rollouts) on \emph{unshifted projected features} ($\alpha_{\mathrm{het}}=0$, $d_{\mathrm{pca}}=128$ unlabeled-difference SVD subspace shared by all linear heads; full-budget deterministic fits on GSM8K $m=800$/$250$ test at $3$B and stratified Levels~$1$--$5$ MATH-500 $m=400$/$125$ test at $7$B) alongside single-run end-to-end LoRA on raw text. \textbf{Panel B:} simulated weak-feedback channels on UltraFeedback ($k=8$, within-prompt proxy \texttt{Skywork-8B} gold $z\uparrow$; mean $\pm$ s.e.\ across $5$ subsample seeds on fixed rollouts, $m=1{,}000$/$250$ at $3$B, $m=400$/$125$ at $7$B). ORM/RM: outcome/reward model; BT+Int: Bradley--Terry with intercept.}\label{tab:llm-main}
\footnotesize
\renewcommand{\arraystretch}{1.04}
\resizebox{\linewidth}{!}{%
\setlength{\tabcolsep}{5.6pt}
\begin{tabular}{@{}lcccc@{}}
\toprule
\multicolumn{5}{@{}l}{\textbf{Panel A: Verifiable Math on Unshifted Features ($\alpha_{\mathrm{het}}=0$, Accuracy $\%$)}}\\
\midrule
& \multicolumn{2}{c}{\texttt{Qwen2.5-3B} \textbf{GSM8K} ($m{=}800$)} & \multicolumn{2}{c}{\texttt{Qwen2.5-7B} \textbf{MATH-500} ($m{=}400$, $91.0\%$ ties)} \\
\cmidrule(lr){2-3}\cmidrule(lr){4-5}
Method & Linear Head & End-to-End LoRA & Linear Head & End-to-End LoRA \\
\midrule
Base policy $\pref$ (Pass@1) & $77.4$ & $77.4$ & $54.3$ & $54.3$ \\
Pointwise BCE ORM ($1$ bit) & \textbf{81.6} & $79.6$ & $56.8$ & $57.6$ \\
KTO-Baseline ORM ($1$ bit) & $78.0$ & $80.0$ & $57.6$ & \textbf{58.4} \\
\textbf{Quotient UAP (Ours, $1$ bit $+1$ unlab.)} & $80.8$ & \textbf{80.8} & \textbf{59.2} & \textbf{58.4} \\
\midrule
Two-Label Paired RM ($2\times$ labels) & $81.6$ & $79.6$ & $60.8$ & $58.4$ \\
\bottomrule
\end{tabular}}

\vspace{5pt}
\resizebox{\linewidth}{!}{%
\setlength{\tabcolsep}{3.0pt}
\begin{tabular}{@{}lcccccc@{}}
\toprule
\multicolumn{7}{@{}l}{\textbf{Panel B: Simulated Weak Feedback on UltraFeedback ($k=8$, Proxy {\mdseries\texttt{Skywork-8B}} Gold $z\uparrow$)}}\\
\midrule
& \multicolumn{2}{c}{\textbf{1-Bit Threshold Log}} & \multicolumn{2}{c}{\textbf{Drifting Scalar Judge}} & \multicolumn{2}{c}{\textbf{Slot-1 Biased Arena} ($\omega{=}0.25$)} \\
\cmidrule(lr){2-3}\cmidrule(lr){4-5}\cmidrule(lr){6-7}
Method [Arena baseline] & $3$B & $7$B & $3$B & $7$B & $3$B & $7$B \\
\midrule
Pointwise BCE [Unsym.\ Concat] & $+0.17${\tiny$\pm.01$} & $+0.15${\tiny$\pm.11$} & $-0.58${\tiny$\pm.01$} & $-0.60${\tiny$\pm.01$} & $-0.09${\tiny$\pm.00$} & $+0.05${\tiny$\pm.00$} \\
KTO-Baseline [Unsym.\ BT+Int] & $+0.24${\tiny$\pm.01$} & $-0.17${\tiny$\pm.11$} & $-0.57${\tiny$\pm.00$} & $-0.58${\tiny$\pm.01$} & $-0.09${\tiny$\pm.00$} & $+0.05${\tiny$\pm.00$} \\
\textbf{Quotient UAP + Copeland (Ours)} & \textbf{$+$0.31}{\tiny$\pm.02$} & \textbf{$+$0.37}{\tiny$\pm.03$} & \textbf{$+$0.31}{\tiny$\pm.02$} & \textbf{$+$0.36}{\tiny$\pm.02$} & \textbf{$+$0.25}{\tiny$\pm.08$} & \textbf{$+$0.35}{\tiny$\pm.03$} \\
\midrule
Clean Two-Label Pair RM ($2\times$ labels) & $+0.32${\tiny$\pm.00$} & $+0.32${\tiny$\pm.00$} & $+0.32${\tiny$\pm.00$} & $+0.32${\tiny$\pm.00$} & $+0.32${\tiny$\pm.00$} & $+0.32${\tiny$\pm.00$} \\
\bottomrule
\end{tabular}}
\end{table}

\paragraph{Setup.}
We evaluate unquantized $16$-bit \texttt{Qwen2.5-3B-Instruct} and \texttt{Qwen2.5-7B-Instruct} \citep{qwen2025qwen25} policies, each serving as both rollout generator $\pref$ and reward backbone. On verifiable math, automated answer extraction checks numerical/string match on grade-school \textbf{GSM8K} \citep{cobbe2021gsm8k} ($3$B) and competition \textbf{MATH} / stratified Levels~$1$--$5$ \textbf{MATH-500} \citep{hendrycks2021measuring,lightman2024lets} ($7$B, where Pass@1 spans $88.8\%$ on Level~$1$ down to $19.2\%$ on Level~$5$, producing $91.0\%$ training ties); we generate $k=16$ test candidates and select among the first $k_0=14$, comparing $\ell_2$-regularized linear heads on an unlabeled $128$-d difference-PCA subspace against end-to-end LoRA adapters \citep{hu2022lora} on raw text. On \textbf{UltraFeedback} \citep{cui2024ultrafeedback}, we score $k=8$ rollouts per prompt with proxy reference model \texttt{Skywork-Reward-Llama-3.1-8B-v0.2} \citep{liu2024skywork} ($85.7\%$ between-prompt score variance at $7$B) and supply each learner's fitting objective with one simulated weak target per prompt across single-bit thresholded logs, drifting scalar judges, and Slot-$1$-biased pairwise choices (\cref{app:experiments}).

\begin{figure}[t]
\centering
\includegraphics[width=\linewidth]{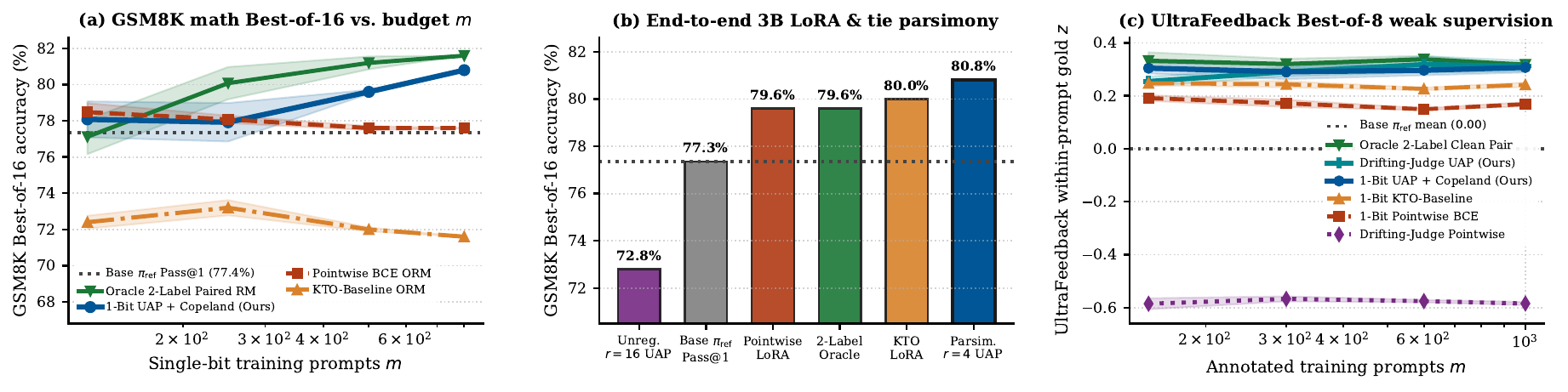}
\caption{\textbf{Sample scaling and LoRA comparison on {\mdseries\texttt{Qwen2.5-3B-Instruct}}} ($7$B counterparts appear in \cref{fig:app-7b}). \textbf{(a)} GSM8K Best-of-$16$ accuracy vs.\ single-bit budget $m$ under mild prompt-difficulty shift ($\alpha_{\mathrm{het}}=0.28$, $5$ seeds). \textbf{(b)} Single-run end-to-end LoRA comparison on raw GSM8K text ($m=800$): higher-capacity, weakly regularized rank-$16$ UAP reaches $72.8\%$, whereas strongly regularized rank-$4$ UAP reaches $80.8\%$ (base Pass@1 $=77.35\%$, rounded to $77.4\%$ in~(a) and $77.3\%$ in~(b)). \textbf{(c)} UltraFeedback Best-of-$8$ within-prompt proxy gold $z$ vs.\ $m$ ($5$ seeds).}
\label{fig:layer2}
\end{figure}

\paragraph{Findings.}
\Cref{tab:llm-main,fig:layer2} (with $7$B scaling and tier breakdowns in \cref{fig:app-7b,tab:app-7b}) clarify when single-bit pairing helps in practice. On unshifted projected features ($\alpha_{\mathrm{het}}=0$; \cref{tab:llm-main}, Panel~A), Pointwise BCE edges out Quotient UAP on $3$B GSM8K ($81.6\%$ vs.\ $80.8\%$, $204/250$ vs.\ $202/250$), whereas on $7$B MATH-500, where prompt difficulty spans Levels~$1$--$5$, single-bit Quotient UAP selects $74/125$ correct solutions ($59.2\%$) compared with $71/125$ for Pointwise BCE ($56.8\%$) and $72/125$ for KTO ($57.6\%$). Under mild prompt-difficulty shift ($\alpha_{\mathrm{het}}=0.28$; \cref{fig:layer2}a, \cref{fig:app-7b}a, \cref{tab:app-7b}b), full-budget Quotient UAP outperforms single-response baselines at both $3$B ($80.8\%$ vs.\ $77.6\%$) and $7$B ($59.2\%$ vs.\ $56.0\%$, improving over Pointwise/KTO on Levels~$1$, $3$, and~$5$). In end-to-end LoRA training on raw text (\cref{fig:layer2}b, \cref{fig:app-7b}b), strongly regularized rank-$4$ Quotient UAP matches or exceeds Two-Label Paired LoRA ($80.8\%$ at $3$B, $58.4\%$ at $7$B) and outperforms a higher-capacity, weakly regularized rank-$16$ configuration ($72.8\%$ and $55.2\%$). Finally, on UltraFeedback (\cref{tab:llm-main}, Panel~B; \cref{fig:layer2}c), Quotient UAP tracks the clean two-label pair model across all three weak channels, whereas simulated judge drift drives Pointwise BCE and KTO below the base policy mean.

\subsection{Which Biases Survive Order Symmetrization?}\label{sec:exp-layer3}

\begin{figure}[t]
\centering
\includegraphics[width=\linewidth]{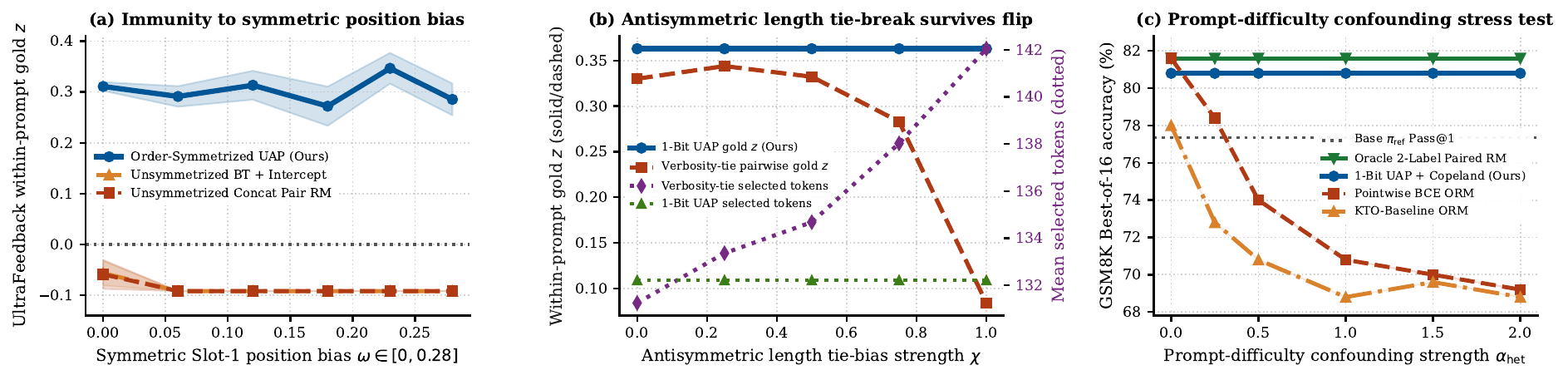}
\caption{\textbf{Diagnostic stress tests on {\mdseries\texttt{Qwen2.5-3B-Instruct}} rollouts} ($5$ seeds). \textbf{(a)} Across symmetric Slot-$1$ preference $\omega\in[0,0.28]$, Order-Symmetrized UAP remains stable around $+0.30$ while unsymmetrized pairwise baselines perform poorly. \textbf{(b)} Antisymmetric verbosity tie-breaking ($\chi\in[0,1]$) survives order reversal, inflating mean selected length by $+10.8$ tokens and lowering proxy gold $z$ at $\chi=1$, whereas single-bit UAP is unaffected. \textbf{(c)} Controlled additive prompt-difficulty shifts $\alpha_{\mathrm{het}}\in[0,2.0]$ on GSM8K degrade Pointwise BCE and KTO while linear Quotient UAP stays invariant.}
\label{fig:layer3}
\end{figure}

Figure~\ref{fig:layer3} illustrates the algebraic invariance boundary of order symmetrization and score differencing (\cref{app:feedback}). Under pairwise arena feedback (\cref{fig:layer3}a), order-symmetrized zero-intercept UAP stays near $+0.30$ across $\omega\in[0,0.28]$ where unsymmetrized Concat and BT+Intercept baselines fail, and linear within-prompt feature differencing eliminates additive prompt-difficulty shifts across $\alpha_{\mathrm{het}}\in[0,2.0]$ on both $3$B GSM8K (\cref{fig:layer3}c, flat at $80.8\%$ vs.\ $69.2\%$ for Pointwise BCE) and $7$B MATH-500 (\cref{tab:app-7b}c, flat at $59.2\%$ vs.\ $44.8\%$ and $44.0\%$). Conversely, when a pairwise judge breaks ties toward longer responses (\cref{fig:layer3}b), that preference reverses sign under response swaps and \emph{survives} order symmetrization (\cref{prop:tie-surrogate}), inflating selected length by $+10.8$ tokens and dropping proxy gold $z$ from $+0.330$ ($\chi=0$) to $+0.084$ ($\chi=1$); single-bit Quotient UAP avoids pairwise tie-breaking judges altogether.

\section{Conclusion}\label{sec:conclusion}

One reward bit per prompt suffices to learn Best-of-$k$ selection whenever $d=\dALN(\cR)<\infty$ and $\pref$ remains queryable for unlabeled rollouts. At fixed confidence, our analysis reduces to:
\begin{align*}
(X,Y,A)+Y'\sim\pref(\cdot\mid X) \ &\Longrightarrow\ \Ex[2L-1\mid U]=\Delta_{r^\star}(U) \\
&\Longrightarrow\ e(\widehat f)=\Otil\big(\sqrt{d/m}\big) \ \Longrightarrow\ \Sh_\gamma \le (1-\gamma)^{k_0}+\tfrac{k_0}{\gamma}\,e(\widehat f).
\end{align*}
Pairing each logged response with one unlabeled draw and randomizing order yields exact preferences on unequal rewards and fair coins on ties without estimating prompt thresholds. Unmarked ties preserve the finite-$d$ learnability boundary while shifting worst-case sample complexity under joint shortfall from $\Otil(d/\varepsilon)$ to $\widetilde\Theta(d/\varepsilon^2)$. Partial-class compression attains this comparison rate, truncated-$k_0$ Copeland selection prevents large-$k$ hub degradation, and score-difference UAP delivers its largest gains when prompt difficulty or judge calibration varies across prompts.

Three structural questions remain open for future study. First, purely offline historical logs without query access to $\pref$ cannot draw fresh within-prompt anchors; characterizing what smoothness or structural assumptions on prompt thresholds $\theta(x)$ restore offline learnability, and how importance-weighted anchors perform under distribution shift between logging and test policies, is a natural theoretical direction. Second, content-coupled tie preferences such as verbosity reverse sign under response swaps and therefore survive order randomization, motivating explicit tie rubrics or covariate-orthogonalized score differences when training on pairwise arena judges. Third, designing data-driven rules that adapt the active slate cap $k_0(x)$ to prompt-level pass rates $p(x)$ without prior knowledge of $\gamma$ could sharpen inference-time compute allocation across heterogeneous reasoning benchmarks.

\bibliographystyle{abbrvnat}
\bibliography{refs}

\newpage
\appendix
\crefalias{section}{appendix}
\crefalias{subsection}{appendix}
\renewcommand{\topfraction}{0.95}
\renewcommand{\bottomfraction}{0.85}
\renewcommand{\textfraction}{0.04}
\renewcommand{\floatpagefraction}{0.88}

\noindent\textbf{Roadmap of the Appendices.}
\Cref{app:feedback} develops order symmetrization across general weak-feedback channels (\cref{tab:catalogue}) and characterizes prompt-confounding vs.\ content tie-breaking boundaries. \Cref{app:pathology,app:indifference,app:universality} give complete proofs of \cref{thm:pathology,thm:indifference,thm:universality} alongside their general partial-class and feedback-invariant extensions. \Cref{app:real} extends the theory to real-valued $[0,1]$ rewards via scale-sensitive semiorders, and \cref{app:experiments} reports complete experimental protocols and multi-seed numerical tables.

\section{General Feedback Reductions and Bias Boundaries}\label{app:feedback}

\paragraph{Order symmetrization for general pairwise laws.}
Recall $\cU=\cX\times\cY\times\cY$, write $\rev u:=(x,y_2,y_1)$ for the reversal of $u=(x,y_1,y_2)$, and let $P$ be any distribution on $(U,L)\in\cU\times[0,1]$ whose pair marginal $P_U=\Dpair$ is reversal-invariant ($Y_1,Y_2\stackrel{\mathrm{i.i.d.}}{\sim}\pref(\cdot\mid X)$). Write $\eta_P(u):=\Ex_P[L\mid U=u]$ and decompose
\begin{equation}\label{eq:app-decomp}
\begin{aligned}
\eta_P(u) &= \tfrac12 + b_P(u) + \tfrac12 s_P(u),\\
b_P(u) &:= \tfrac12\big(\eta_P(u)+\eta_P(\rev u)-1\big)=b_P(\rev u),\qquad
s_P(u) := \eta_P(u)-\eta_P(\rev u)=-s_P(\rev u),
\end{aligned}
\end{equation}
into symmetric \emph{position bias} $b_P$ and antisymmetric \emph{quotient skew} $s_P$. Define the \emph{order symmetrization} $P^\circ$ as the law of $(U^\circ,L^\circ)$ set to $(U,L)$ or $(\rev U,1-L)$ with probability $\tfrac12$ each via an independent fair coin $Z\sim\Bern(\tfrac12)$. We say $P$ is \emph{$\beta$-faithful} ($\beta\in(0,1]$, with convention $\sgn(0):=0$) if $\sgn s_P(u)=\sgn\Delta_{r^\star}(u)$ $\Dpair$-a.e.\ and $|s_P(u)|\ge\beta$ for $\Dpair$-a.e.\ $u$ with $\Delta_{r^\star}(u)\ne 0$.

\begin{lemma}[Exact cancellation of symmetric nuisances]\label{lem:symmetrization}
Under reversal-invariant marginal $P_U=\Dpair$, $U^\circ$ has marginal $\Dpair$ and conditional mean
\begin{equation}\label{eq:app-sym}
\eta_{P^\circ}(u) := \Ex_{P^\circ}[L^\circ\mid U^\circ=u] = \tfrac12\big(\eta_P(u) + 1 - \eta_P(\rev u)\big) = \tfrac12 + \tfrac12 s_P(u)\qquad (\Dpair\text{-a.e.\ }u\in\cU).
\end{equation}
For binary labels $L^\circ\in\{0,1\}$, $\Prob_{P^\circ}(L^\circ=1\mid U^\circ=u)=\tfrac12+\tfrac12 s_P(u)$. For scalar ratings $A\in[0,1]$ paired with independent $Y'\sim\pref(\cdot\mid X)$ via $U=(X,Y,Y')$ and soft target $L_{\mathrm{soft}}^\circ:=(1-Z)(1-A)+ZA\in[0,1]$, using $L_{\mathrm{soft}}^\circ$ directly in \eqref{eq:uap-loss} induces the exact same population logistic objective as fresh binarization $\widetilde A\sim\Bern(A)$ ($L_{\mathrm{bin}}^\circ:=(1-Z)(1-\widetilde A)+Z\widetilde A$) while reducing conditional label variance by $\tfrac12(\Ex[A(1-A)\mid x,y_1]+\Ex[A(1-A)\mid x,y_2])$.
\end{lemma}

\begin{proof}
Because $d\Dpair(\rev u)=d\Dpair(u)$ and $Z\sim\Bern(\tfrac12)$ is independent of $(U,L)$, the two branches $(U,L)$ and $(\rev U,1-L)$ induce identical marginals $\Dpair$ on $U^\circ$, hence contribute with equal conditional weight $\tfrac12$ at $\Dpair$-almost every $u$, giving \eqref{eq:app-sym}. For scalar $A\in[0,1]$, $\Ex[\widetilde A\mid X,Y,Y',A]=A$ implies $\Ex[L_{\mathrm{bin}}^\circ\mid U^\circ,A,Z]=L_{\mathrm{soft}}^\circ$, so linearity of \eqref{eq:uap-loss} in $L$ preserves population risk while the law of total variance subtracts $\Ex[\mathrm{Var}(\widetilde A\mid A)\mid U^\circ=u]$.
\end{proof}

\begin{table}[t]
\centering
\caption{\textbf{Reduction of alignment supervision formats to quotient skew} $s_P(x,y_1,y_2)=\eta_P(u)-\eta_P(\rev u)$ (\cref{prop:catalogue}), with $\Delta:=r^\star(x,y_2)-r^\star(x,y_1)$, $r_y:=r^\star(x,y)\in\{0,1\}$, slate size $K_{\mathrm{ann}}\ge 2$, and margin $\beta\in(0,1]$. Here $\varphi_x:\{0,1\}\to[0,1]$ is a prompt-dependent judge calibration map, $\Psi_x:\{-1,0,1\}\to[0,1]$ and $\omega(u)=\omega(\rev u)$ satisfy $\Psi_x+\omega\in[0,1]$, and $\chi_{\mathrm{tie}}(u)=1-\chi_{\mathrm{tie}}(\rev u)\in[0,1]$ is a content tie-breaker.}\label{tab:catalogue}
\footnotesize
\setlength{\tabcolsep}{4pt}
\renewcommand{\arraystretch}{1.04}
\begin{tabular}{@{}>{\raggedright\arraybackslash}p{0.285\linewidth}>{\raggedright\arraybackslash}p{0.235\linewidth}>{\raggedright\arraybackslash}p{0.235\linewidth}>{\raggedright\arraybackslash}p{0.18\linewidth}@{}}
\toprule
Supervision format & Quotient skew $s_P(x,y_1,y_2)$ & Uniform faithfulness condition & Strict margin $\beta$ \\
\midrule
(a) Multi-label slate ($K_{\mathrm{ann}}\ge 2$) & $\sgn\Delta$ & always (ties visible in slate) & $1$\\
(b) Single bit $A\in\{0,1\}$ + $1$ unlab. & $\Delta$ & always (ties unmarked) & $1$\\
(c) Uncalibrated judge, mean $\varphi_x(r_y)$ & $\varphi_x(r_{y_2})-\varphi_x(r_{y_1})$ & $\inf_x(\varphi_x(1)-\varphi_x(0))\ge\beta>0$ & $\inf_x(\varphi_x(1)-\varphi_x(0))$\\
(d) Forced choice + slot bias $\omega(u)$ & $\Psi_x(\Delta)-\Psi_x(-\Delta)$ & $\inf_x(\Psi_x(1)-\Psi_x(-1))\ge\beta>0$ & $\inf_x(\Psi_x(1)-\Psi_x(-1))$\\
(e) Top-$1$ choice of $K_{\mathrm{ann}}$ rollouts & $\Prob(I{=}j\mid u)-\Prob(I{=}i\mid u)$ & uniform strict monotonicity & $\inf_{\Delta\ne 0}|s_P|\ge\beta>0$\\
\midrule
(f) Content/verbosity tie-break $\chi_{\mathrm{tie}}$ & $2\chi_{\mathrm{tie}}(u)-1$ on ties & fails if $\Prob(\Delta{=}0,\chi_{\mathrm{tie}}\ne\tfrac12)>0$ & unfaithful\\
\bottomrule
\end{tabular}
\end{table}

\begin{proposition}[Verification of \cref{tab:catalogue}]\label{prop:catalogue}
Rows~(a)--(e) of \cref{tab:catalogue} (and any finite convex mixture thereof with fixed or reversal-invariant weights) yield $P_U=\Dpair$ with the stated quotient skews $s_P$, whereas row~(f) violates faithfulness whenever $\Dpair(\{\Delta_{r^\star}(u)=0,\ \chi_{\mathrm{tie}}(u)\ne\tfrac12\})>0$:
\begin{enumerate}[label=(\roman*),leftmargin=*,nosep]
\item \emph{Multi-label $K_{\mathrm{ann}}$-slate (row~a):} Drawing distinct $(i,j)\in[K_{\mathrm{ann}}]^2$ uniformly and setting $L=g_{r^\star}(X,Y^{(i)},Y^{(j)})$ on strict pairs and $L\sim\Bern(\tfrac12)$ on ties gives $s_P(u)=\sgn\Delta_{r^\star}(u)$ ($\beta=1$).
\item \emph{Single bit / uncalibrated judge + $1$ unlabeled anchor (rows~b--c):} Pairing $(X,Y,A)$ ($\Ex[A\mid x,y]=\varphi_x(r^\star(x,y))$) with independent $Y'\sim\pref(\cdot\mid X)$ via $U=(X,Y,Y')$ and $L=1-\widetilde A$ ($\widetilde A\sim\Bern(A)$) gives $\eta_P(x,y_1,y_2)=1-\varphi_x(r^\star(x,y_1))$ and $s_P(x,y_1,y_2)=\varphi_x(r^\star(x,y_2))-\varphi_x(r^\star(x,y_1))$ (recovering row~(b) for $\varphi_x(v)=v$ and class-conditional flip rates $\nu_0(x),\nu_1(x)$ when $\beta=\inf_x(1-\nu_0(x)-\nu_1(x))>0$).
\item \emph{Slot-biased choice vs.\ content tie-breaking (rows~d, f):} Under $\eta_P(u)=\Psi_x(\Delta_{r^\star}(u))+\omega(u)\in[0,1]$ with $\omega(\rev u)=\omega(u)$, $\omega$ cancels in $s_P(u)=\Psi_x(\Delta_{r^\star}(u))-\Psi_x(-\Delta_{r^\star}(u))$; conversely, if $\eta_P(u)=\chi_{\mathrm{tie}}(u)=1-\chi_{\mathrm{tie}}(\rev u)$ on ties, $s_P(u)=2\chi_{\mathrm{tie}}(u)-1\ne 0$ wherever $\chi_{\mathrm{tie}}(u)\ne\tfrac12$.
\item \emph{Top-$1$ choice over $K_{\mathrm{ann}}\ge 2$ rollouts (row~e):} If top slot $I\in[K_{\mathrm{ann}}]$ given reward vector $v\in\{0,1\}^{K_{\mathrm{ann}}}$ has distribution $(\psi_l(x;v))_{l=1}^{K_{\mathrm{ann}}}$ ($\sum_l\psi_l=1$) strictly increasing in $v_l$ and nonincreasing in $v_{-l}$ with uniform gap $\ge\beta_0>0$, sampling distinct $(i,j)$ uniformly, setting $U=(X,Y^{(i)},Y^{(j)})$, and setting $L=1$ if $I=j$, $0$ if $I=i$, and $\Bern(\tfrac12)$ otherwise yields $s_P(x,y_1,y_2)=\frac{1}{2K_{\mathrm{ann}}(K_{\mathrm{ann}}-1)}\sum_{i\ne j}\Ex_{v_{-ij}}[(\psi_j(x;v)-\psi_j(x;v'))+(\psi_i(x;v')-\psi_i(x;v))]$, where $v$ sets $(v_i,v_j)=(r_{y_1},r_{y_2})$ and $v'$ swaps $(v_i,v_j)$, giving $\beta\ge\beta_0/K_{\mathrm{ann}}>0$.
\end{enumerate}
\end{proposition}

\begin{proof}
Target-independent slot selection from i.i.d.\ rollouts ensures $U\sim\Dpair$ in~(i, iv), and independent anchor sampling ensures $U\sim\Dpair$ in~(ii). Subtracting $\eta_P(\rev u)$ from $\eta_P(u)$ yields each skew formula; in~(iv), when $r_{y_2}>r_{y_1}$, $v_j=1>0=v_j'$ and $v_i=0<1=v_i'$ with $v_{-ij}$ shared, so both bracketed differences are $\ge\beta_0$ (and $0$ when $r_{y_1}=r_{y_2}$). Reversal-invariant mixtures preserve $P_U=\Dpair$ and $\beta\ge\min_l\beta_l$.
\end{proof}

\begin{example}[Closed-form prompt-confounding reversal vs.\ score-difference invariance]\label{ex:simpson}
Let prompts carry difficulty $D_X\sim\mathcal N(0,1)$, features follow $\phi(X,Y)=\alpha_{\mathrm{het}} D_X w^\star+\xi_{X,Y}$ ($\xi_{X,Y}\mid X\sim\mathcal N(0,I_p)$, $\|w^\star\|_2=1$), and rewards follow $r^\star(X,Y)=\one\{\langle w^\star,\xi_{X,Y}\rangle\ge\kappa D_X\}$ ($\kappa>0$, pass rate $\Phi(-\kappa D_X)$ where $\Phi$ is the standard normal CDF). Orthogonal decomposition along $w^\star$ and $Z_0:=(\langle w^\star,\xi_{X,Y}\rangle-\kappa D_X)/\sqrt{1+\kappa^2}\sim\mathcal N(0,1)$ gives
\[
\Ex\big[(A-\tfrac12)\phi(X,Y)\big] = \frac{1-\alpha_{\mathrm{het}}\kappa}{\sqrt{2\pi(1+\kappa^2)}}\,w^\star.
\]
Because the Gaussian probit conditional law is nondegenerate along every direction, the population pointwise logistic BCE objective $\mathcal L_{\mathrm{BCE}}(w,b)$ is strictly convex and coercive; whenever $\alpha_{\mathrm{het}}>1/\kappa$, rotational symmetry and its negative directional derivative along $w^\star$ at $(0,0)$ yield a unique minimizer $w_{\mathrm{pw}}=c_{\mathrm{pw}}w^\star$ with $c_{\mathrm{pw}}<0$ ($b=0$), inverting within-prompt rankings on every test prompt. Under Quotient UAP \eqref{eq:uap-pair}--\eqref{eq:uap-loss} on $U=(X,Y_1,Y_2)$, $\phi(X,Y_2)-\phi(X,Y_1)=\xi_{X,Y_2}-\xi_{X,Y_1}$ cancels $\alpha_{\mathrm{het}}D_X w^\star$ identically, and $\Ex[(L-\tfrac12)(\phi(X,Y_2)-\phi(X,Y_1))]=\frac{1}{\sqrt{2\pi(1+\kappa^2)}}w^\star$ stays positively aligned with $w^\star$ for all $\alpha_{\mathrm{het}}\in\mathbb R$.
\end{example}

\begin{proposition}[Verbosity tie-breaking survives order symmetrization]\label{prop:tie-surrogate}
Consider a two-feature linear score $s_w(x,y)=w_{\mathrm{qual}}\phi_{\mathrm{qual}}(x,y)+w_{\mathrm{len}}\phi_{\mathrm{len}}(x,y)$ whose within-prompt differences $(\Delta_{\mathrm{qual}},\Delta_{\mathrm{len}})\sim\mathcal N(0,I_2)$ are independent, where an arena judge chooses the second response with probability $\one\{\Delta_{\mathrm{qual}}>0\}$ on $\{|\Delta_{\mathrm{qual}}|>\tau_0\}$ ($\tau_0>0$) and breaks ties $\{|\Delta_{\mathrm{qual}}|\le\tau_0\}$ (mass $\rho:=\Prob(|\Delta_{\mathrm{qual}}|\le\tau_0)\in(0,1)$) with probability $\tfrac12+\tfrac\chi2\sgn(\Delta_{\mathrm{len}})$ ($\chi\in(0,1]$). After order symmetrization, $\Ex[L^\circ-\tfrac12\mid\Delta_{\mathrm{qual}},\Delta_{\mathrm{len}}]=\tfrac12\sgn(\Delta_{\mathrm{qual}})\one\{|\Delta_{\mathrm{qual}}|>\tau_0\}+\tfrac\chi2\sgn(\Delta_{\mathrm{len}})\one\{|\Delta_{\mathrm{qual}}|\le\tau_0\}$. Consequently: (i)~when $\chi=1$, $0\text{--}1$ risk on $(U^\circ,L^\circ)$ assigns error $\tfrac\rho2$ to the pure quality comparator $\one\{\Delta_{\mathrm{qual}}>0\}$ vs.\ $\tfrac{1-\rho}{2}$ to the length-only comparator $\one\{\Delta_{\mathrm{len}}>0\}$, strictly favoring length-only whenever $\rho>\tfrac12$; and (ii)~for any $\lambda>0$ and $\chi>0$, the unique population minimizer $(w_{\mathrm{qual}}^\star,w_{\mathrm{len}}^\star)$ of \eqref{eq:uap-loss} satisfies $w_{\mathrm{len}}^\star>0$ (strictly increasing in $\chi$ for fixed $\tau_0$), which on $k=2$ slates selects a longer, lower-$\phi_{\mathrm{qual}}$ candidate with positive probability.
\end{proposition}

\begin{proof}
For~(i), when $\chi=1$, $\one\{\Delta_{\mathrm{qual}}>0\}$ errs on $\{|\Delta_{\mathrm{qual}}|\le\tau_0\}$ whenever $\sgn(\Delta_{\mathrm{qual}})\ne\sgn(\Delta_{\mathrm{len}})$ (probability $\tfrac\rho2$ by independence), whereas $\one\{\Delta_{\mathrm{len}}>0\}$ errs only on $\{|\Delta_{\mathrm{qual}}|>\tau_0,\ \sgn(\Delta_{\mathrm{len}})\ne\sgn(\Delta_{\mathrm{qual}})\}$ (probability $\tfrac{1-\rho}{2}$), and $\tfrac{1-\rho}{2}<\tfrac\rho2\iff\rho>\tfrac12$. For~(ii), differentiating the strongly convex $\ell_2$-regularized population logistic risk $\mathcal L_\lambda(w_{\mathrm{qual}},w_{\mathrm{len}})$ at $w_{\mathrm{len}}=0$ gives $\frac{\partial\mathcal L_\lambda}{\partial w_{\mathrm{len}}}(w_{\mathrm{qual}},0)=\Ex[(\sigma(w_{\mathrm{qual}}\Delta_{\mathrm{qual}})-\eta_{P^\circ})\Delta_{\mathrm{len}}]=-\frac{\chi\rho}{2}\Ex[|\Delta_{\mathrm{len}}|]=-\frac{\chi\rho}{\sqrt{2\pi}}<0$, forcing $w_{\mathrm{len}}^\star>0$; implicit differentiation of $\nabla\mathcal L_\lambda(w^\star)=0$ gives $\frac{\partial w^\star}{\partial\chi}=(\nabla^2\mathcal L_\lambda(w^\star))^{-1}(0,\frac{\rho}{\sqrt{2\pi}})^\top$, whose second entry is positive since off-diagonal Hessian entries vanish by reflection symmetry of $\Delta_{\mathrm{len}}$ at $w_{\mathrm{len}}$ or positivity of the $2\times 2$ inverse when $\Delta_{\mathrm{qual}},\Delta_{\mathrm{len}}$ are independent (indeed, when $w_{\mathrm{qual}}^\star>0$, $\{-\tau_0<\Delta_{\mathrm{qual}}<0,\ \Delta_{\mathrm{len}}>-w_{\mathrm{qual}}^\star\Delta_{\mathrm{qual}}/w_{\mathrm{len}}^\star\}$ has positive Gaussian measure where $s_{w^\star}$ picks the lower-$\phi_{\mathrm{qual}}$, larger-$\phi_{\mathrm{len}}$ response).
\end{proof}

\section{The Cost of Hidden Ties: Proofs for \texorpdfstring{\cref{sec:pathology,sec:learn-indiff}}{Sections 2 and 3.1}}\label{app:pathology}

\begin{proofof}{\cref{thm:pathology} and the single-bit lower bound of \cref{thm:indifference}}
Consider the discrete $d$-block threshold class \eqref{eq:running-model} on prompt space $\cX=[d]\times\mathbb N$ and response space $\cY=\{-1,+1\}$, where $\phi((j,i),y)=y e_j\in\mathbb R^d$ and
\begin{equation}\label{eq:app-block-class}
\cR := \Big\{ r_{w,\theta}((j,i),y) = \one\big\{w_j y \ge \theta(j,i)\big\} \ :\ w\in\{-1,+1\}^d,\ \ \theta:\cX\to\{-2,0,+2\} \Big\}.
\end{equation}
\emph{Dimension claims.} For any $n$ distinct prompts $x_1,\dots,x_n\in\cX$ and any responses $y_1,\dots,y_n\in\cY$, varying $\theta(x_t)\in\{-2,+2\}$ realizes every binary vector $(r_{w,\theta}(x_t,y_t))_{t=1}^n\in\{0,1\}^n$, so $\VC(\cR)=\infty$. Conversely, within block $j$, every pair $u=((j,i),-1,+1)$ has $g_{r_{w,\theta}}(u)=\star$ if $\theta(j,i)\in\{-2,+2\}$ and $g_{r_{w,\theta}}(u)=\one\{w_j=+1\}$ if $\theta(j,i)=0$ (and the opposite bit for $((j,i),+1,-1)$, with $\star$ when $y_1=y_2$). Thus all strict predictions in block $j$ are determined by the single bit $w_j$, preventing any two pairs in the same block from being shattered simultaneously, while $\{((1,1),-1,+1),\dots,((d,1),-1,+1)\}$ is shattered by setting $\theta(j,1)=0$ and varying $w\in\{-1,+1\}^d$. Hence $\dALN(\cR)=d$.

\emph{Part~(a): Revealed-tie upper bound.} Suppose each training prompt $X_t$ supplies two conditional i.i.d.\ labeled responses $(Y_{t,1},Y_{t,2})\sim\pref(\cdot\mid X_t)^2$, and fix $\varepsilon\in(0,1/128]$ and $k\ge\lceil 2\log(2/\varepsilon)\rceil$. Set $k_0:=\lceil 2\log(2/\varepsilon)\rceil\le k$, so $(1-\tfrac12)^{k_0}\le\varepsilon/2$. By \cref{thm:universality}, any learned comparator $\widehat f$ satisfies $\Sh_{1/2}\le\varepsilon/2 + 2k_0\,e(\widehat f)$. Let $S_{\mathrm{strict}}$ collect the strict training pairs ($r^\star(X_t,Y_{t,1})\ne r^\star(X_t,Y_{t,2})$), of size $m_{\mathrm{strict}}\sim\Bin(m,\alpha)$ where $\alpha:=\Prob_{\Dpair}(\Delta_{r^\star}(U)\ne 0)$ (outputting $\widehat f\equiv 0$ if $m_{\mathrm{strict}}=0$). If $\alpha\le\varepsilon/(4k_0)$, then every comparator trivially satisfies $e(\widehat f)\le\alpha\le\varepsilon/(4k_0)$ and $\Sh_{1/2}\le\varepsilon$. Otherwise $\alpha>\varepsilon/(4k_0)$: conditioned on $m_{\mathrm{strict}}=n_0\ge 1$, $S_{\mathrm{strict}}$ consists of $n_0$ i.i.d.\ draws from $\Dpair(\cdot\mid\Delta_{r^\star}\ne 0)$ labeled deterministically by $g_{r^\star}(U)$ (realizable by $\{g_r:r\in\cR\}$, $\VC=d$), so partial-class sample compression \citep[Theorem~7]{alon2022partial} reconstructs $\widehat f$ satisfying $\Prob(\widehat f(U)\ne g_{r^\star}(U)\mid \Delta_{r^\star}(U)\ne 0)\le\Otil(d/n_0)$ with conditional probability at least $0.995$. By the multiplicative Chernoff bound, $\Prob(m_{\mathrm{strict}}\ge\alpha m/2)\ge 0.995$ once $m\ge 32 k_0\log(200)/\varepsilon$; on the intersection (probability $\ge 0.99$), $\alpha$ cancels in $e(\widehat f)=\alpha\,\Prob(\widehat f\ne g_{r^\star}\mid \Delta_{r^\star}\ne 0)\le\Otil(d/m)\le\varepsilon/(4k_0)$ for $m=\Otil(dk_0/\varepsilon)=\Otil(d/\varepsilon)$.

\emph{Part~(b) and single-bit comparison lower bound.} Fix $\varepsilon\in(0,1/128]$, $k\ge 2$, and $m\le d/(2^{14}\varepsilon^2)$. Set informative density $\rho:=32\varepsilon\in(0,\tfrac14]$, choose per-block pool size $N\ge\max\{64m,\,\lceil 2^{12}\log(200)/(d\rho^2)\rceil\}$, let $D_\cX=\mathrm{Unif}([d]\times[N])$, and let $\pref(\cdot\mid x)=\mathrm{Unif}(\{-1,+1\})$ for all $x$ (since $D_\cX$ and $\pref$ are fixed and known, extra adaptive unlabeled draws from $\pref$ can be simulated internally by the learner). Place the prior $\Pi$ on $(w,\theta)$ where $w_1,\dots,w_d\stackrel{\mathrm{i.i.d.}}{\sim}\mathrm{Unif}(\{-1,+1\})$ and, independently for every $(j,i)\in[d]\times[N]$,
\[
\theta(j,i) = \begin{cases}
0 & \text{with probability }\rho\quad (\text{informative: }p(x)=\tfrac12),\\
-2 & \text{with probability }\frac{1-\rho}{2}\quad (\text{easy tie: }p(x)=1),\\
+2 & \text{with probability }\frac{1-\rho}{2}\quad (\text{hard tie: }p(x)=0).
\end{cases}
\]
Let $T$ denote the full training transcript $((X_t,Y_t,A_t))_{t=1}^m$ together with internal learner randomness, let $\mathcal V_{\mathrm{train}}:=\{X_1,\dots,X_m\}$ ($|\mathcal V_{\mathrm{train}}|\le m$), and let $E$ be the event that $X_1,\dots,X_m$ are pairwise distinct ($\Prob(E^c)\le\binom{m}{2}/(dN)\le\frac{1}{32}$). Conditioned on $E,w,X_{1:m},Y_{1:m}$, the visited thresholds $(\theta(X_t))_{t=1}^m$ are independent, and $B_t:=Y_t(2A_t-1)\in\{-1,+1\}$ equals $w_{J_t}$ on $\theta(X_t)=0$ while $\one\{B_t=w_{J_t}\}+\one\{B_t=-w_{J_t}\}=1$ across the two symmetric non-informative branches $\theta(X_t)=\mp 2$, yielding independent coins with
\[
\Prob(B_t = w_{J_t}\mid E,w,X_{1:m},Y_{1:m}) = \rho\cdot 1 + \frac{1-\rho}{2}\cdot 1 = \frac{1+\rho}{2}.
\]
Let $P_{+j}$ and $P_{-j}$ denote the marginal laws of $T$ given $w_j=+1$ and $w_j=-1$ (integrating out $w_{-j}$ and $\theta$). On $E$, flipping $w_j$ affects only the $m_j:=|\{t:J_t=j\}|$ observations in block $j$; since $\mathrm{KL}(\Bern(\frac{1+\rho}{2})\,\|\,\Bern(\frac{1-\rho}{2}))\le\frac{2\rho^2}{1-\rho^2}\le 3\rho^2$, Pinsker's inequality and concavity give
\[
\mathrm{TV}(P_{+j},P_{-j}) \ \le\ \Prob(E^c) + \sqrt{\tfrac12\Ex[m_j]\cdot 3\rho^2} \ =\ \frac{1}{32} + \sqrt{\frac{3m\rho^2}{2d}} \ \le\ \frac{1}{32} + \sqrt{\frac{3\cdot 2^{10}}{2\cdot 2^{14}}} \ <\ \frac{1}{2}.
\]
For any selector $\widehat J$ (respectively, any total comparator $\widehat f$), define for each prompt $x=(j,i)\in[d]\times[N]$ the target-only test error $q_x(T,w):=\Prob_{Y^{(1:k)}}(Y^{(\widehat J)}\ne w_j\mid T,w,X=x)$ (respectively, $q_x^{\mathrm{cmp}}(T,w):=\Prob(\widehat f(x,Y_1,Y_2)\ne g_{r_{w,0}}(x,Y_1,Y_2)\mid T,w,Y_1\ne Y_2)$), and set $Q:=\frac{1}{dN}\sum_{x} q_x(T,w)\in[0,1]$. Notice $q_x(T,w)$ depends only on $(T,w)$, not $\theta$: for every $k\ge 2$, the test slate is all-$(-w_j)$ with probability $2^{-k}$ (forcing $Y^{(\widehat J)}\ne w_j$) and non-constant with probability $1-2^{1-k}$ (forming a randomized test of $w_j$ from $T$, which by Le~Cam's two-point bound errs with average probability $\ge\tfrac12(1-\mathrm{TV}(P_{+j},P_{-j}))>\tfrac14$), so $\Ex[q_x(T,w)] > 2^{-k} + \tfrac14(1-2^{1-k}) = \tfrac14 + 2^{-k-1} > \tfrac14$ (and similarly $\Ex[q_x^{\mathrm{cmp}}(T,w)]>\tfrac14$). Thus $\Ex[Q]>\tfrac14$, implying $\Prob(Q>\tfrac18)>\tfrac17$.

Now condition on $(T,w)$: for all unseen prompts $x\notin\mathcal V_{\mathrm{train}}$, the indicators $H_x:=\one\{\theta(x)=0\}$ were never accessed during training and remain conditionally i.i.d.\ $\Bern(\rho)$. On $\{x\notin\mathcal V_{\mathrm{train}},\,H_x=1\}$, $p(x)=\tfrac12\ge\gamma$, so $\Sh_{1/2}(T)\ge D:=\frac{1}{dN}\sum_{x\notin\mathcal V_{\mathrm{train}}}H_x q_x(T,w)$ (and $e(\widehat f)\ge\tfrac12 D^{\mathrm{cmp}}$ since $\Prob(Y_1\ne Y_2)=\tfrac12$). Because $|\mathcal V_{\mathrm{train}}|\le m$ and $m/(dN)\le\frac{1}{64}$, $\Ex[D\mid T,w]\ge\rho(Q-\frac{1}{64})$, and Hoeffding's inequality conditioned on $(T,w)$ gives $\Prob(D<\rho(Q-\frac{1}{32})\mid T,w)\le\exp(-2dN(\rho/64)^2)\le\frac{1}{100}$. On $\{Q>\tfrac18\}$ and this concentration event (probability $>\frac17-\frac{1}{100}>\frac{1}{33}$), $D>\rho(\tfrac18-\tfrac{1}{32})=\frac{3\rho}{32}=3\varepsilon>\varepsilon$ (and $e(\widehat f)>\tfrac32\varepsilon>\varepsilon$). Averaging over $\Pi$ yields a fixed $(w^\star,\theta^\star)\in\cR$ on which $\Prob_T(\Sh_{1/2}>\varepsilon)>\frac{1}{33}$ (proving~(b)) and $\Prob_T(e(\widehat f)>\varepsilon)>\frac{1}{33}$. Repeating on block $1$ alone ($D_\cX=\mathrm{Unif}(\{1\}\times[N])$ with $N$ large enough that $\Prob(E^c)+\exp(-2N(\rho/64)^2)\le\delta/2$) and applying the Bretagnolle--Huber bound $\tfrac12(1-\mathrm{TV}(P_{+1},P_{-1}\mid E))\ge\tfrac14 e^{-3m\rho^2}$ forces $m=\Omega(\log(1/\delta)/\varepsilon^2)$ for $\delta\in(0,1/16]$, establishing the worst-class single-bit lower bound $\Omega(\min\{1,\sqrt{(d+\log(1/\delta))/m}\})$ in \cref{thm:indifference}.
\end{proofof}

\begin{proposition}[Star-completion blowup and partial-loss ERM tie-coin overfitting]\label{prop:erm-fail}
There exists a partial concept class $\cH\subseteq\{0,1,\star\}^{\mathbb N}$ with $\VC(\cH)=1$ such that:
\begin{enumerate}[label=(\roman*),leftmargin=*,nosep]
\item Both constant completions $\pi_0(\star)=0$ and $\pi_1(\star)=1$ satisfy $\VC(\pi_0(\cH))=\VC(\pi_1(\cH))=\infty$.
\item For every fixed $\zeta\in(0,\tfrac13)$, there exists a sequence of $\cH$-realizable distributions $(P_m)_{m\ge 1}$ on $\mathbb N\times\{0,1\}$ ($1-\zeta$ tie mass) such that as $m\to\infty$, minimizing $\ell(h(u),L)=\one\{h(u)\ne\star,\ h(u)\ne L\}+\tfrac12\one\{h(u)=\star\}$ over $\cH$ attains minimum empirical risk $\tfrac14(1+\zeta)+o_{\Prob}(1)<\tfrac12(1-\zeta)$ while every ERM solution abstains ($\widehat h_{\mathrm{ERM}}=\star$) on the strict support with probability $1-O_\zeta(1/m)$, incurring population excess partial risk $\tfrac\zeta2$ (and excess $0\text{--}1$ risk $\tfrac\zeta2$ under fair-coin tie breaking or $\zeta$ under $\star\mapsto 1$).
\end{enumerate}
\end{proposition}

\begin{proof}
For $S\subset\mathbb N$ and $b\in\{0,1\}$, let $h_{S,b}(u)=b$ on $S$ and $\star$ outside $S$. Set $\mathcal E_{\mathrm{even}}:=\{4,6,8,\dots\}$, $\mathcal O_{\mathrm{odd}}:=\{5,7,9,\dots\}$, and $\cH:=\{h_{\{1\},0},h_{\{2\},0},h_{\{2\},1}\}\cup\{h_{S,1}:S\subset\mathcal E_{\mathrm{even}}\text{ finite}\}\cup\{h_{T,0}:T\subset\mathcal O_{\mathrm{odd}}\text{ finite}\}$. Only $\{2\}$ is shattered while no $h\in\cH$ outputs both $0$ and $1$, so $\VC(\cH)=1$; meanwhile $\pi_0(\cH)$ shatters every finite subset of $\mathcal E_{\mathrm{even}}$ and $\pi_1(\cH)$ shatters every finite subset of $\mathcal O_{\mathrm{odd}}$, giving~(i). For~(ii), set $N=m^3$ and let $P_m$ place mass $\zeta$ at $(1,0)$ ($h^\star=h_{\{1\},0}$) and mass $1-\zeta$ uniformly on $\{4,6,\dots,2N+2\}$ with $L\sim\Bern(\tfrac12)$. On an $m$-sample without tie collisions (probability $1-O(1/m)$), $h^\star$ has empirical risk concentrating around $\tfrac12(1-\zeta)$, whereas $\widehat h:=h_{\{U_i:U_i\ge 4,L_i=1\},1}\in\cH$ pays $0$ where $L_i=1$ and $\tfrac12$ where $L_i=0$ (attaining the pointwise minimum on distinct ties), concentrating around $\tfrac14(1+\zeta)<\tfrac12(1-\zeta)$. By Hoeffding's inequality, with probability $1-O_\zeta(1/m)$ every ERM minimizer lies in $\{h_{S,1}:S\subset\mathcal E_{\mathrm{even}}\}$, hence outputs $\star$ at $u=1$ (true label $0$).
\end{proof}

\section{Learning up to Indifference: Proofs for \texorpdfstring{\cref{sec:learn-indiff,sec:practical}}{Sections 3.1 and 3.3}}\label{app:indifference}

\begin{fact}[Partial-class sample compression {\citep[Theorem~7 and Lemma~36]{alon2022partial}}]\label{fact:compression}
Every partial class $\cH\subseteq\{0,1,\star\}^{\cU}$ with $\VC(\cH)=d<\infty$ admits compression and reconstruction maps $(\kappa,\mathsf{rec})$ with nondecreasing length bound $\ell(n)=\Otil(d\log(2n+2))$ ($\ell(n)=0$ when $d=0$): for every $\cH$-realizable binary sample $S=((u_i,y_i))_{i=1}^n$ ($n\ge 0$, returning $f\equiv 0$ when $n=0$ and $d\ge 1$, or the unique strict completion when $d=0$), $\kappa(S)$ selects an ordered sequence of at most $\ell(n)$ examples from $S$ plus at most $\ell(n)$ side bits, and the reconstructed total classifier $f=\mathsf{rec}(\kappa(S)):\cU\to\{0,1\}$ satisfies $f(u_i)=y_i$ for all $i\in[n]$ (mapping invalid messages to $f\equiv 0$).
\end{fact}

\begin{algorithm}[t]
\DontPrintSemicolon
\footnotesize
\caption{Compress and Validate (General Partial-Class Indifference Learner)}\label{alg:cv}
\KwIn{Sample $S=((U_i,L_i))_{i=1}^{m}\sim P^{m}$ ($m\ge 2,\ L_i\in\{0,1\}$); compression/reconstruction $(\kappa,\mathsf{rec})$ for $\cH$}
\KwOut{Total binary comparator $\widehat f:\cU\to\{0,1\}$}
Split $S$ into $S_1=((U_i,L_i))_{i=1}^{m_1}$ ($m_1=\lfloor m/2\rfloor$) and holdout $S_2=((U_i,L_i))_{i=m_1+1}^{m}$ ($m_2=m-m_1$)\;
Form candidate pool $\cF(S_1)$ containing $f\equiv 0$ and $\mathsf{rec}(((U_{i_q},L_{i_q}))_{q=1}^{r_{\mathrm{msg}}},\xi)$ over all index tuples $(i_1,\dots,i_{r_{\mathrm{msg}}})\in[m_1]^{r_{\mathrm{msg}}}$ ($0\le r_{\mathrm{msg}}\le\ell(m_1)$) and side-bit strings $\xi\in\{0,1\}^{\le\ell(m_1)}$\;
\Return the first $\widehat f\in\cF(S_1)$ minimizing empirical holdout risk $\widehat R_{S_2}(f):=\frac{1}{m_2}\sum_{i=m_1+1}^{m}\one\{f(U_i)\ne L_i\}$\;
\end{algorithm}

We prove a general noisy, scale-truncated theorem that yields \cref{thm:indifference} at $\tau=0$ (where $a_P=\Delta_{r^\star}\in\{-1,0,+1\}$) and powers our general-feedback and real-valued extensions in \cref{app:universality,app:real}. For any pair law $P$ on $\cU\times\{0,1\}$, write $a_P(u):=2\Prob_P(L=1\mid U=u)-1$, $h_P(u):=\one\{a_P(u)>0\}$ on $\{a_P\ne 0\}$ and $\star$ on $\{a_P=0\}$, $0\text{--}1$ risk $R_P(f):=\Prob_P(f(U)\ne L)$, and excess $0\text{--}1$ risk $\Exc_P(f):=R_P(f)-\inf_{f'}R_P(f')=\Ex[|a_P(U)|\one\{a_P(U)\ne 0,\ f(U)\ne h_P(U)\}]$.

\begin{theorem}[General noisy and scale-truncated indifference learning]\label{thm:app-general-indiff}
Let $\tau\ge 0$ and suppose some $h'\in\cH\subseteq\{0,1,\star\}^{\cU}$ with $\VC(\cH)=d<\infty$ agrees with $h_P$ $P_U$-a.e.\ on $\cU_\tau:=\{u:|a_P(u)|>\tau\}$. For any $m\ge 2$ and $\delta\in(0,1)$, \cref{alg:cv} achieves, with probability at least $1-\delta$,
\begin{equation}\label{eq:app-scale-bound}
\Exc_P(\widehat f) \ \le\ \Ex\big[|a_P(U)|\,\one\{0<|a_P(U)|\le\tau\}\big] + \Otil\!\left(\sqrt{\frac{d+\log(1/\delta)}{m}}\right).
\end{equation}
Conversely, for any $d\ge 1$, any $\cH$ with $\VC(\cH)=d$, and any $\varepsilon,\delta\in(0,1/16]$, achieving $\Exc_P(\widehat f)\le\varepsilon$ with probability $1-\delta$ across all laws $P$ satisfying $h_P\in\cH$ ($\tau=0$) requires $m=\Omega((d+\log(1/\delta))/\varepsilon^2)$ samples (and $d=\infty$ is not PAC learnable).
\end{theorem}

\begin{proof}
Write $\ell:=\ell(m_1)=\Otil(d\log m_1)$ ($\ell=0$ if $d=0$) and $B_\tau:=\Ex[|a_P(U)|\one\{0<|a_P(U)|\le\tau\}]$. Assume $m_1>2\ell$ (otherwise \eqref{eq:app-scale-bound} holds trivially since $\Exc_P(\widehat f)\le 1$). The number of tuple-and-bit specifications is at most $N_{\mathrm{msg}}:=(m_1+1)^\ell 2^{\ell+1}$, so $|\cF(S_1)|\le N_{\mathrm{msg}}+1$ and $\log|\cF(S_1)|=O(1)+\Otil(d\log^2 m)$.

Call a draw $(U_i,L_i)$ \emph{above-scale clean} if $U_i\in\cU_\tau$ and $L_i=h_P(U_i)$, and define $v_\tau(f):=\Prob_P(U\in\cU_\tau,\ L=h_P(U),\ f(U)\ne h_P(U))$. For every $u\in\cU_\tau$, $h_P(u)\in\{0,1\}$ and $\Prob_P(L=h_P(u)\mid U=u)=\tfrac12(1+|a_P(u)|)\ge |a_P(u)|$ (since $|a_P(u)|\le 1$), whence $\Exc_P(f)\le B_\tau + v_\tau(f)$. Set $t:=\log(2(N_{\mathrm{msg}}+1)/\delta)/(m_1-\ell)$ (assuming $t<1$, else $\Exc_P\le 1$ is trivial). Fix any tuple $(i_1,\dots,i_{r_{\mathrm{msg}}})$ with distinct index set $I\subseteq[m_1]$ ($|I|\le r_{\mathrm{msg}}\le\ell$) and side bits $\xi$: conditioned on $(U_i,L_i)_{i\in I}$, the reconstructed classifier $f$ is fixed while the remaining $m_1-|I|\ge m_1-\ell$ draws in $S_1$ are i.i.d.\ from $P$, so if $v_\tau(f)>t$, $f$ commits zero clean violations outside $I$ with probability at most $(1-t)^{m_1-\ell}\le e^{-(m_1-\ell)t}$ (likewise for $f\equiv 0$). By a union bound over all $\le N_{\mathrm{msg}}+1$ specifications, with probability at least $1-\delta/2$ every $f\in\cF(S_1)$ consistent with all above-scale clean draws in $S_1$ satisfies $v_\tau(f)\le t$. Because the above-scale clean subsample inside $S_1$ is a.s.\ realizable by $h'\in\cH$, compressing it via \cref{fact:compression} places some $f_{\mathrm{good}}\in\cF(S_1)$ consistent with all above-scale clean draws into $\cF(S_1)$, giving $\Exc_P(f_{\mathrm{good}})\le B_\tau+t$. Conditioned on $S_1$, Hoeffding's inequality and a union bound over $\cF(S_1)$ on $S_2$ yield $\sup_{f\in\cF(S_1)}|\widehat R_{S_2}(f)-R_P(f)|\le\sqrt{\log(4|\cF(S_1)|/\delta)/(2m_2)}$ with probability $1-\delta/2$, so $\Exc_P(\widehat f)\le\Exc_P(f_{\mathrm{good}})+2\sqrt{\log(4|\cF(S_1)|/\delta)/(2m_2)}$, proving \eqref{eq:app-scale-bound}. Setting $\tau=0$ on \eqref{eq:core-identity} yields \cref{thm:indifference}.

For the noisy lower bound ($\varepsilon,\delta\le 1/16$), if $\{u_1,\dots,u_d\}$ is shattered by $\cH$, define $P_b$ ($b\in\{0,1\}^d$) with $U\sim\mathrm{Unif}(\{u_1,\dots,u_d\})$ and $\Prob(L=1\mid U=u_j)=\tfrac12+4\varepsilon(2b_j-1)$ ($h_{P_b}\in\cH$); single-bit flips satisfy $\mathrm{KL}(P_b^m\,\|\,P_{b^{(j)}}^m)\le 256 m\varepsilon^2/d$, so for $m\le d/(2048\varepsilon^2)$ Assouad's lemma gives average misordering rate $\ge\tfrac38$ (forcing $\Prob(\Exc_{P_b}(\widehat f)>\varepsilon)\ge\tfrac27$ on some $P_b$ since $\Exc_{P_b}\le\varepsilon$ requires misordering rate $\le\tfrac18$), while testing a single $\Bern(\tfrac12\pm 2\varepsilon)$ coin at confidence $1-\delta$ requires $\Omega(\log(1/\delta)/\varepsilon^2)$ \citep{massart2006risk}. When $d=\infty$, shattering $2m$ noiseless points under uniform $P_U$ and random target bits leaves $\ge m$ unseen points in any $m$-sample, forcing expected risk $\ge\tfrac14$.
\end{proof}

\begin{proposition}[Score-difference VC bound without abstention blowup]\label{prop:score-vc}
Let $\cS\subseteq\mathbb R^{\cX\times\cY}$ be a scoring class whose difference class $\Delta\cS:=\{(x,y_1,y_2)\mapsto s(x,y_2)-s(x,y_1):s\in\cS\}$ has finite pseudo-dimension $d_\cS=\Pdim(\Delta\cS)<\infty$. Then $\cF_\cS:=\{u\mapsto\one\{\Delta s(u)>0\}:s\in\cS\}$ satisfies $\VC(\cF_\cS)\le d_\cS$. Moreover, under any symmetrized $\beta$-faithful law $P^\circ$, if some $s^\star\in\cS$ is strictly order-consistent with $r^\star$ ($r^\star(x,y_2)>r^\star(x,y_1)\implies s^\star(x,y_2)>s^\star(x,y_1)$), then $e(f_{s^\star})=0$ and $0\text{--}1$ ERM over $\cF_\cS$ on $m$ draws from $P^\circ$ achieves $\Exc_{P^\circ}(\widehat f)\le\varepsilon$ with probability $1-\delta$ in $m=\Otil((d_\cS+\log(1/\delta))/\varepsilon^2)$ samples.
\end{proposition}

\begin{proof}
By definition, $\Pdim(\Delta\cS)$ is the VC dimension of the subgraph class $\{(u,t)\mapsto\one\{\Delta s(u)>t\}:s\in\cS\}$ on $\cU\times\mathbb R$; restricting the domain to the slice $\cU\times\{0\}$ yields $\VC(\cF_\cS)\le d_\cS$. Order consistency implies $f_{s^\star}(u)=1$ when $\Delta_{r^\star}(u)>0$ and $f_{s^\star}(u)=0$ when $\Delta_{r^\star}(u)<0$, so $e(f_{s^\star})=0$ and $f_{s^\star}$ attains the Bayes $0\text{--}1$ risk under $P^\circ$. Standard VC uniform convergence \citep[Theorem~12.6]{devroye1996probabilistic} yields the sample bound.
\end{proof}

\begin{proposition}[Surrogate calibration of logistic Quotient UAP]\label{prop:uap-calibration}
For any measurable score $s:\cX\times\cY\to\mathbb R$ with $f_s(u):=\one\{\Delta s(u)>0\}$ and any symmetrized law $P^\circ$, let $\mathcal L_{\mathrm{UAP}}(s):=\Ex_{P^\circ}[\log(1+e^{\Delta s(U^\circ)})-L^\circ\Delta s(U^\circ)]$ and $\mathcal L_{\mathrm{UAP}}^\star:=\inf_{g:\cU\to\mathbb R}\Ex_{P^\circ}[\log(1+e^{g(U^\circ)})-L^\circ g(U^\circ)]$. Then:
\begin{enumerate}[label=(\alph*),leftmargin=*,nosep]
\item Under single-bit logs \eqref{eq:uap-pair}, $e(f_s)\le (\mathcal L_{\mathrm{UAP}}(s)-\mathcal L_{\mathrm{UAP}}^\star)/\log 2$ (\eqref{eq:log2-calibration}).
\item Under any $\beta$-faithful law $P$, we have $\Exc_{P^\circ}(f_s)\le\sqrt{2(\mathcal L_{\mathrm{UAP}}(s)-\mathcal L_{\mathrm{UAP}}^\star)}$ and strict error $e(f_s)\le\beta^{-1}\sqrt{2(\mathcal L_{\mathrm{UAP}}(s)-\mathcal L_{\mathrm{UAP}}^\star)}$. In particular, if $|s_P(u)|<1$ $\Dpair$-a.e.\ and the finite Bayes logit $\log\frac{1+s_P(u)}{1-s_P(u)}$ lies in $\Delta\cS$, minimizing $\mathcal L_{\mathrm{UAP}}$ over $\cS$ attains $\mathcal L_{\mathrm{UAP}}^\star$ with $e(f_s)=0$ and $\Delta s(u)=0$ on ties $\Dpair$-a.e.
\end{enumerate}
\end{proposition}

\begin{proof}
At any $u$ with $\eta=\eta_{P^\circ}(u)=\tfrac12+\tfrac12 s_P(u)$, pointwise excess cross-entropy over $\inf_{z\in\mathbb R}[\log(1+e^z)-\eta z]$ equals $\mathrm{KL}(\Bern(\eta)\,\|\,\Bern(\sigma(\Delta s(u))))$ (with $\inf_z=0$ approached as $z\to\pm\infty$ when $\eta\in\{0,1\}$). In~(a), $\eta\in\{0,\tfrac12,1\}$: ties pay $\ge\log 2$, while on strict pairs any error $f_s(u)\ne g_{r^\star}(u)$ implies $(2\eta-1)\Delta s(u)\le 0$ and pays $\log(1+e^{|\Delta s(u)|})\ge\log 2$, giving \eqref{eq:log2-calibration}. In~(b), whenever $f_s(u)\ne g_{r^\star}(u)$ on a strict pair, $(2\eta-1)\Delta s(u)\le 0$ so $\eta$ and $\sigma(\Delta s(u))$ lie on opposite sides of $\tfrac12$; Pinsker's inequality gives $\mathrm{KL}(\Bern(\eta)\,\|\,\Bern(\sigma(\Delta s(u))))\ge 2(\eta-\tfrac12)^2=\tfrac12 s_P(u)^2$. Writing $\one_{\mathrm{err}}(u):=\one\{\Delta_{r^\star}(u)\ne 0,\ f_s(u)\ne g_{r^\star}(u)\}$, Cauchy--Schwarz yields $\Exc_{P^\circ}(f_s)=\Ex[|s_P|\one_{\mathrm{err}}]\le\sqrt{2\,\Ex[\mathrm{KL}]}=\sqrt{2(\mathcal L_{\mathrm{UAP}}(s)-\mathcal L_{\mathrm{UAP}}^\star)}$, and $|s_P|\ge\beta$ on strict pairs divides by $\beta$.
\end{proof}

\section{Truncated Copeland Selection and Universality: Proofs for \texorpdfstring{\cref{sec:copeland}}{Section 3.2}}\label{app:universality}

\begin{lemma}[Copeland win-count certificate]\label{lem:certificate}
Fix deterministic candidate values $v_1,\dots,v_{k_0}\in[0,1]$, threshold $t\in(0,1]$, and $G_t:=|\{j\in[k_0]:v_j\ge t\}|\ge 1$. For any total comparator $f$, let $M$ be the total number of straddling pairs $\{i,j\}\subseteq[k_0]$ ($\max(v_i,v_j)\ge t>\min(v_i,v_j)$) on which $f$ prefers the below-$t$ endpoint. If $\widehat J=\min\arg\max_{j\in[k_0]}W_j(f)$ satisfies $v_{\widehat J}<t$, then $M\ge\lceil G_t/2\rceil$.
\end{lemma}

\begin{proof}
Write $A_t:=\{i:v_i\ge t\}$ ($|A_t|=G=G_t$) and $B_t:=[k_0]\setminus A_t$. Any $\widehat J\in B_t$ wins at most $(k_0-G-1)$ internal matches in $B_t$ plus at most $M$ misordered straddling matches: $W_{\widehat J}(f)\le k_0-G-1+M$. Meanwhile, $A_t$ wins all $\binom{G}{2}$ internal matches and $G(k_0-G)-M$ straddling matches, so its average score is $\frac1G\sum_{i\in A_t}W_i(f)=(k_0-G)+\frac{G-1}{2}-\frac{M}{G}$. Optimality $W_{\widehat J}(f)\ge\frac1G\sum_{i\in A_t}W_i(f)$ rearranges to $M(1+\frac1G)\ge\frac{G+1}{2}$, hence $M\ge\lceil G/2\rceil$.
\end{proof}

\begin{proofof}{\cref{thm:universality} (Transfer bound and real-valued generalization)}
Extend $\Delta_r(u):=r(x,y_2)-r(x,y_1)\in[-1,1]$ and $g_r(u)\in\{0,1,\star\}$ via \eqref{eq:quotient-op} to any $r^\star:\cX\times\cY\to[0,1]$. Letting $q_\gamma(x):=\sup\{t\in[0,1]:\pref(r^\star(x,Y)\ge t\mid x)\ge\gamma\}$ and $(z)_+:=\max\{z,0\}$, we prove that upper-$\gamma$-quantile shortfall $\Sh_\gamma^{\mathrm{real}}:=\Ex[(q_\gamma(X)-r^\star(X,Y^{(\widehat J)}))_+]$ satisfies
\begin{equation}\label{eq:app-real-transfer}
\Sh_\gamma^{\mathrm{real}} \ \le\ (1-\gamma)^{k_0} + \frac{k_0}{\gamma}\,\Ex_{U\sim\Dpair}\!\big[|\Delta_{r^\star}(U)|\,\one\{g_{r^\star}(U)\ne\star,\ f(U)\ne g_{r^\star}(U)\}\big],
\end{equation}
which reduces directly to \eqref{eq:transfer} for binary $r^\star\in\{0,1\}$ (where $q_\gamma(x)=\one\{p(x)\ge\gamma\}$ and $|\Delta_{r^\star}|=1$ on strict pairs). Fix prompt $x$ and $t\in(0,1]$ with $p=p_t(x):=\pref(r^\star(x,Y)\ge t\mid x)>0$, and let $M_{ij}\in\{0,1\}$ ($1\le i<j\le k_0$) indicate that $\{Y^{(i)},Y^{(j)}\}$ straddles $t$ and $f$ prefers the $<t$ endpoint, with mean $e_t(x):=\Prob(M_{12}=1\mid X=x)$. By \cref{lem:certificate}, $\one\{r^\star(x,Y^{(\widehat J)})<t\}\le\one\{G_t=0\}+\frac{2}{\max\{G_t,1\}}\sum_{i<j}M_{ij}$. When $e_t(x)>0$, conditioned on $M_{ij}=1$ at $X=x$, one of $\{Y^{(i)},Y^{(j)}\}$ is $\ge t$ and the remaining $k_0-2$ draws are i.i.d., so $G_t=1+Z$ with $Z\sim\Bin(k_0-2,p)$ and $\Ex[M_{ij}/\max\{G_t,1\}\mid X=x]=e_t(x)\int_0^1(1-p+pz)^{k_0-2}dz=e_t(x)\frac{1-(1-p)^{k_0-1}}{(k_0-1)p}\le\frac{e_t(x)}{(k_0-1)p}$ (which also holds trivially when $e_t(x)=0$). Summing $2\Ex[M_{ij}/\max\{G_t,1\}\mid X=x]$ over $\binom{k_0}{2}$ pairs cancels $k_0-1$ to give $\Prob(r^\star(x,Y^{(\widehat J)})<t\mid X=x)\le(1-p_t(x))^{k_0}+k_0 e_t(x)/p_t(x)$. By upper continuity of measure, $p_t(x)\ge\gamma$ for all $t\in(0,q_\gamma(x)]$; integrating over $t\in(0,q_\gamma(x)]$ and using $\int_0^1 e_t(x)dt=\Ex[|\Delta_{r^\star}(U)|\one\{g_{r^\star}(U)\ne\star,f(U)\ne g_{r^\star}(U)\}\mid X=x]$ yields \eqref{eq:app-real-transfer}. Combining \eqref{eq:transfer} at $k_0=k_\star(\gamma,\varepsilon)$ ($(1-\gamma)^{k_0}\le\varepsilon/2$) with \cref{thm:indifference} at target error $\gamma\varepsilon/(2k_\star)$ yields \eqref{eq:sample-bound}, while \cref{thm:app-universality} below proves the $d=\infty$ converse.
\end{proofof}

\begin{remark}[Tightness of $k_0/\gamma$ and deceptive-hub overoptimization]\label{rem:transfer}
Both factors in $(k_0/\gamma)e(f)$ are tight up to constants when $\gamma\le\tfrac12$ and $k_0\gamma\ge 2$: (a)~if a prompt has good mass $\gamma$, ordinary bad mass $1-\gamma-\mu$, and a ``deceptive hub'' bad set of mass $\mu\le 1/k_0$ that $f$ ranks above all other responses (ordering all other strict pairs correctly), then $e(f)=2\gamma\mu$; any untruncated $k$-slate ($\mu\le 1/k$) hits a hub with probability $1-(1-\mu)^k\ge k\mu/2$, forcing $\Sh_\gamma^{\mathrm{full}\text{-}k}\ge\frac{k}{4\gamma}e(f)$, whereas truncating at $k_0$ caps shortfall at $(1-\gamma)^{k_0}+\frac{k_0}{2\gamma}e(f)$ (with excess over $(1-\gamma)^{k_0}$ at least $\Omega((k_0/\gamma)e(f))$ since $k_0\mu[(1-\mu)^{k_0-1}-(1-\mu-\gamma)^{k_0-1}]=\Omega(k_0\mu)$ for $k_0\gamma\ge 2$); (b)~if $f$ ranks both good responses (mass $\gamma$) and a bad subset (mass $\mu'\le\min\{\gamma,1-\gamma\}$) above all remaining responses while always favoring the earlier slot within $\gamma\cup\mu'$, then $e(f)=\gamma\mu'$ and Copeland selects whichever of $\gamma\cup\mu'$ appears first, incurring shortfall $[1-(1-\gamma-\mu')^{k_0}]\frac{\mu'}{\gamma+\mu'}=\Omega(\gamma^{-2}e(f))$.
\end{remark}

\paragraph{General feedback-invariant universality and shared information-theoretic lower bound.}
Say an observation family is \emph{$K_{\mathrm{ann}}$-local} ($K_{\mathrm{ann}}\in\mathbb N$) if each training observation $A_t$ at $X_t\sim D_\cX$ is generated by a fixed conditional channel depending on $r^\star$ only through the $K_{\mathrm{ann}}$ reward values $r^\star(X_t,Y_t^{(1:K_{\mathrm{ann}})})$ at target-independently drawn candidates (and \emph{uniformly $\beta$-faithful} if a known extraction rule using $\le 1$ extra unlabeled draw produces i.i.d.\ $(U_t,L_t)$ with $U_t\sim\Dpair$ and $\beta$-faithful binary law $P$, covering rows~(a)--(e) of \cref{tab:catalogue} after Bernoulli binarization of soft targets).

\begin{lemma}[Information-theoretic necessity under local or finite-alphabet feedback]\label{lem:mi-lower}
Let $B=(B_1,\dots,B_n)\sim\mathrm{Unif}(\{0,1\}^n)$ index candidate rewards $r_B$ under fixed target-independent $(D_\cX,\pref)$, and let $T$ be the full learner transcript (including internal randomness and arbitrary adaptive unlabeled draws from $\pref$) from $m$ training observations. Then: (i)~if each observation takes values in an $M_{\mathrm{obs}}$-ary alphabet, $I(B;T)\le m\log M_{\mathrm{obs}}$; and (ii)~for binary rewards $r_B\in\{0,1\}^{\cX\times\cY}$ under any (possibly continuous/randomized) $K_{\mathrm{ann}}$-local channel, $I(B;T)\le m K_{\mathrm{ann}}\log 2$. Consequently, the posterior guessing biases $b_i(T):=|\Prob(B_i=1\mid T)-\tfrac12|$ satisfy $\sum_{i=1}^n\Ex[b_i(T)^2]\le \frac12 I(B;T)$.
\end{lemma}

\begin{proof}
Let $R$ collect all exogenous target-independent randomness (prompts, candidate slots, unlabeled draws from $\pref$, and channel/learner seeds), independent of $B$. In~(i), $T$ is a deterministic function of $(R,A_{1:m})$, so $I(B;T)\le I(B;R,A_{1:m})=I(B;A_{1:m}\mid R)\le H(A_{1:m}\mid R)\le m\log M_{\mathrm{obs}}$. In~(ii), $(R,A_{1:m})$ is a deterministic function of $(R,\{r_B(X_t,Y_t^{(1:K_{\mathrm{ann}})})\}_{t=1}^m)$, bounding $I(B;T)\le m K_{\mathrm{ann}}\log 2$ by data processing. By independence of $B_1,\dots,B_n$ and Pinsker's inequality, $\sum_{i=1}^n I(B_i;T)\le I(B;T)$ and $I(B_i;T)=\Ex_T[\mathrm{KL}(\Bern(\Prob(B_i=1\mid T))\,\|\,\Bern(\tfrac12))]\ge 2\Ex_T[b_i(T)^2]$.
\end{proof}

\begin{theorem}[Universal binary learnability across faithful local feedback]\label{thm:app-universality}
Under any uniformly $\beta$-faithful, $K_{\mathrm{ann}}$-local feedback model on binary rewards $\cR\subseteq\{0,1\}^{\cX\times\cY}$, Best-of-$k$ selection is distribution-free PAC learnable if and only if $d=\dALN(\cR)<\infty$: for $d<\infty$ and all $k\ge k_0=\max\{2,\lceil\gamma^{-1}\log(2/\varepsilon)\rceil\}$, $m=\Otil((d+\log(1/\delta))/(\beta^2\gamma^4\varepsilon^2))$ observations achieve $\Prob(\Sh_\gamma\le\varepsilon)\ge 1-\delta$, whereas if $d=\infty$, for every $(m,k)$ there exist $(D_\cX,\pref)$ (with $p(x)=\tfrac12$ everywhere) and $r^\star\in\cR$ on which $\Prob(\Sh_{1/2}>1/8)\ge 1/7$.
\end{theorem}

\begin{proof}
\emph{Sufficiency.} Run \cref{alg:cv} on $\{g_r:r\in\cR\}$ ($\VC=d$) over $m$ extracted symmetrized pairs from $P^\circ$ at target risk $\varepsilon_1=\beta\gamma\varepsilon/(2k_0)$ and confidence $\delta$. By \cref{thm:app-general-indiff} ($\tau=0$) and $|s_P|\ge\beta$ on strict pairs, $\beta e(\widehat f)\le\Exc_{P^\circ}(\widehat f)\le\varepsilon_1$ with probability at least $1-\delta$ over the training and pair-extraction randomness, yielding $\Sh_\gamma\le(1-\gamma)^{k_0}+(k_0/\gamma)(\varepsilon_1/\beta)\le\varepsilon$.

\emph{Necessity ($d=\infty$).} Fix $(k,m)$ and pick $n\ge 16 k m K_{\mathrm{ann}}$ pairs $u_i=(x_i,y_i^{(0)},y_i^{(1)})$ shattered by $\{g_r:r\in\cR\}$ with witnesses $r_B\in\cR$ for $B\sim\mathrm{Unif}(\{0,1\}^n)$. Grouping $I_x:=\{i:x_i=x\}$ ($n_x=|I_x|$), all $2n_x$ endpoints at prompt $x$ are distinct \citep[Lemma~3]{hanneke2026towards}; set $D_\cX(x)=n_x/n$ and $\pref(y_i^{(0)}\mid x)=\pref(y_i^{(1)}\mid x)=\frac{1}{2n_x}$ ($p(x)=\tfrac12$ everywhere). On an independent test $k$-slate $Y^{(1:k)}$ at $X$, let $S_{\mathrm{test}}\subseteq I_X$ be the indices hit by the $k$ draws ($|S_{\mathrm{test}}|\le k$); conditioned on $(T,X,Y^{(1:k)})$, any selector picks an endpoint of some $i_\star\in S_{\mathrm{test}}$ and succeeds with probability $\le\tfrac12+\max_{i\in S_{\mathrm{test}}}b_i(T)$. Since $\Ex[\max_{i\in S_{\mathrm{test}}}b_i(T)^2\mid T]\le\sum_{x}\frac{n_x}{n}\cdot\frac{k}{n_x}\sum_{i\in I_x}b_i(T)^2=\frac{k}{n}\sum_{i=1}^n b_i(T)^2$, \cref{lem:mi-lower}(ii) and Cauchy--Schwarz yield $\Ex[\max_{i\in S_{\mathrm{test}}}b_i(T)]\le\sqrt{\frac{kmK_{\mathrm{ann}}\log 2}{2n}}\le\frac{1}{4}$. Hence $\Ex_{B,T}[\Sh_{1/2}]\ge\frac14$, forcing $\Prob_T(\Sh_{1/2}>1/8)\ge\frac17$ on some $r_B\in\cR$.
\end{proof}

\section{Real-Valued Rewards and Scale-Sensitive Semiorders}\label{app:real}

For real-valued rewards $\cR\subseteq[0,1]^{\cX\times\cY}$ and scale $t_0\ge 0$, define the $t_0$-semiorder truncation $g_r^{t_0}(u):=g_r(u)$ if $|\Delta_r(u)|>t_0$ and $\star$ if $|\Delta_r(u)|\le t_0$, with scale-sensitive alignment dimension $\dALN(\cR,t_0):=\VC(\{g_r^{t_0}:r\in\cR\})$ (for linear classes $c(x)+\langle w,\phi(x,y)\rangle$ in $\mathbb R^p$, homogeneous halfspaces on $\phi(x,y_2)-\phi(x,y_1)$ bound $\dALN(\cR,t_0)\le p$ uniformly for all $t_0\ge 0$).

\begin{lemma}[Gap-proportional skew of standard preference and rating models]\label{lem:bt-thurstone}
Suppose a pairwise law $P$ satisfies $\sgn s_P(u)=\sgn\Delta_{r^\star}(u)$ and $\lambda_-|\Delta_{r^\star}(u)|\le|s_P(u)|\le\lambda_+|\Delta_{r^\star}(u)|$ ($0<\lambda_-\le\lambda_+$) across $u\in\cU$. This holds for: (a)~Bradley--Terry + symmetric slot bias $\eta_P(u)=\sigma(\Delta_{r^\star}(u)/T)+\omega(u)\in[0,1]$ ($T>0$, $\lambda_-=\tanh(\frac{1}{2T}),\ \lambda_+=\frac{1}{2T}$); (b)~Thurstone + symmetric slot bias $\eta_P(u)=\Phi(\Delta_{r^\star}(u)/\sigma_0)+\omega(u)\in[0,1]$ ($\sigma_0>0$, $\lambda_-=2\Phi(1/\sigma_0)-1,\ \lambda_+=\frac{2}{\sigma_0\sqrt{2\pi}}$); and (c)~bi-Lipschitz judge ratings $\Ex[A\mid x,y]=\varphi_x(r^\star(x,y))\in[0,1]$ with $\varphi_x$ strictly increasing and slope in $[\lambda_-,\lambda_+]$ paired with one unlabeled anchor.
\end{lemma}

\begin{proof}
Concavity of odd functions $\tanh(\frac{t}{2T})$ and $2\Phi(t/\sigma_0)-1$ on $t\in[0,1]$ bounds them between their secant at $t=1$ and tangent at $t=0$, giving~(a,b); (c) follows from $s_P(x,y_1,y_2)=\varphi_x(r^\star(x,y_2))-\varphi_x(r^\star(x,y_1))$.
\end{proof}

\begin{theorem}[Real-valued Best-of-$k$ sufficiency]\label{thm:real-suff}
Under the gap-proportional skew condition of \cref{lem:bt-thurstone} with known $0<\lambda_-\le\lambda_+$, set $k_0=\max\{2,\lceil\gamma^{-1}\log(2/\varepsilon)\rceil\}$ and $\tau=\lambda_-\gamma\varepsilon/(4k_0)$. If $d_\tau:=\dALN(\cR,\tau/\lambda_+)<\infty$, running \cref{alg:cv} on $\{g_r^{\tau/\lambda_+}:r\in\cR\}$ over $m$ binarized order-symmetrized draws from $P^\circ$ together with truncated-$k_0$ Copeland selection achieves $\Prob(\Sh_\gamma^{\mathrm{real}}\le\varepsilon)\ge 1-\delta$ for all $k\ge k_0$ from $m=\Otil((d_\tau+\log(1/\delta))/(\lambda_-^2\gamma^4\varepsilon^2))$ observations.
\end{theorem}

\begin{proof}
On $\cU_\tau=\{|s_P(u)|>\tau\}$, $|s_P|\le\lambda_+|\Delta_{r^\star}|$ implies $|\Delta_{r^\star}(u)|>\tau/\lambda_+$, so $g_{r^\star}^{\tau/\lambda_+}$ agrees with $h_{P^\circ}=g_{r^\star}$ on $\cU_\tau$. By \cref{thm:app-general-indiff}, $m$ samples from $P^\circ$ yield $\Exc_{P^\circ}(\widehat f)\le 2\tau$ with probability at least $1-\delta$, whence $\lambda_-\Ex[|\Delta_{r^\star}|\one_{\mathrm{err}}]\le\Exc_{P^\circ}(\widehat f)\le 2\tau$ and \eqref{eq:app-real-transfer} gives $\Sh_\gamma^{\mathrm{real}}\le(1-\gamma)^{k_0}+(k_0/\gamma)(2\tau/\lambda_-)\le\varepsilon$.
\end{proof}

\begin{proposition}[Continuous-digit leakage vs.\ finite-alphabet necessity]\label{prop:leakage}
(a)~There exists $\cR\subseteq[0,1]^{\mathbb N\times\{0,1\}}$ with $\dALN(\cR,t_0)=\infty$ for all $t_0\in[0,1)$ such that $m=1$ exact real-valued observation $A=r^\star(X,Y)\in[0,1]$ achieves $\Sh_\gamma^{\mathrm{real}}\le(1-\gamma)^k\le\varepsilon$ for all $k\ge\lceil\gamma^{-1}\log(1/\varepsilon)\rceil$; (b)~conversely, if $\{g_r^{t_0}:r\in\cR\}$ shatters arbitrarily many pairs at distinct prompts for some $t_0>0$ (automatic when $|\cY|<\infty$ and $\dALN(\cR,t_0)=\infty$), then for every $m\ge 1$, $k\ge 2$, and finite feedback alphabet $M_{\mathrm{obs}}<\infty$ (including $A\sim\Bern(r^\star(X,Y))$ with the exact same mean and skew as~(a)), some environment incurs $\Ex[\Sh_{1/2}^{\mathrm{real}}]\ge\frac{3t_0}{16}$.
\end{proposition}

\begin{proof}
For~(a), encode $\xi\in\{0,1\}^{\mathbb N}$ into $c(\xi):=\tfrac14\sum_{i\ge 1}\xi_i 3^{-i}\in[0,\tfrac18]$ and set $r_\xi(i,\xi_i)=1-c(\xi)$, $r_\xi(i,1-\xi_i)=c(\xi)$: fixing $\xi_1=\dots=\xi_{i_0}=0$ gives $c(\xi)\le\tfrac18 3^{-i_0}$ and shatters $\{(i,0,1):i>i_0\}$ at gap $1-2c(\xi)\ge 1-\tfrac14 3^{-i_0}>t_0$, yet one noiseless draw recovers $c(\xi)=\min(A,1-A)$ and $\xi$ exactly, so picking $\arg\max_{j\in[k]}r_\xi(X,Y^{(j)})$ misses the top endpoint with probability $\le(1-\gamma)^k$. For~(b), pick $n\ge\max\{1,32 m\log M_{\mathrm{obs}}\}$ shattered pairs at distinct prompts $x_1,\dots,x_n$ with uniform $D_\cX$ and $\pref(\cdot\mid x_i)=\mathrm{Unif}(\{y_i^{(0)},y_i^{(1)}\})$ ($q_{1/2}(x_i)$ equals the higher endpoint); \cref{lem:mi-lower}(i) gives $\frac1n\sum_{i=1}^n\Ex[b_i(T)]\le\sqrt{\frac{m\log M_{\mathrm{obs}}}{2n}}\le\frac18$, so $\Ex_{B,T}[\Sh_{1/2}^{\mathrm{real}}]\ge t_0(\tfrac12-\frac1n\sum_i\Ex[b_i(T)])\ge\frac{3t_0}{8}>\frac{3t_0}{16}$.
\end{proof}

\section{Experimental Protocols and Numerical Results}\label{app:experiments}

\subsection{Unified Configuration and Implementation Protocols}

\begin{table}[!ht]
\centering
\caption{\textbf{Unified experimental configuration} across synthetic benchmarks (\cref{sec:exp-layer1}) and open-weight \texttt{Qwen2.5-3B/7B-Instruct} Best-of-$k$ evaluations (\cref{sec:exp-layer2,sec:exp-layer3}).}\label{tab:app-config}
\footnotesize
\setlength{\tabcolsep}{3.3pt}
\renewcommand{\arraystretch}{1.03}
\resizebox{\linewidth}{!}{%
\begin{tabular}{@{}lllllll@{}}
\toprule
Benchmark & Policy / Backbone & Train $m$ ($\times$ rollouts) & Test prompts ($\times\,k$) & Active cap $k_0$ & Feature / LoRA parameterization & Trials \\
\midrule
Fig.\ 2(a) Confounding & Linear $d{=}16$ (\texttt{float64}) & $125\dots 8{,}000$ ($\times\,2$) & $3{,}000$ ($\times\,16$) & $k_0{=}16$ & $\ell_2$ logistic / KTO-style ($\lambda\in[10^{-5},5{\cdot}10^{-3}]$) & $16$ \\
Fig.\ 2(b) Rate Jump & Block signs $d{=}16$ & $128\dots 16{,}384$ & $40$-pt $\zeta$-grid $\sup_\zeta$ & Pairwise & Block majority / Prop.\ B.1 ERM & $400$ \\
Fig.\ 2(c) Hub Slates & $1\%$ deceptive hubs & Analytical comparator & $25{,}000$ ($\times\,k\in[2,64]$) & $k_0{=}15$ & $\gamma{=}0.25$, regular acc.\ $98.5\%$ & $25$k \\
GSM8K Math ($3$B) & \texttt{Qwen2.5-3B-Instruct} & $125\dots 800$ ($\times\,2$) & $250$ ($\times\,16$) & $k_0{=}14$ & $4{,}096\to 128$ unlab.\ $\Delta$-PCA ($\lambda{=}0.5$); LoRA $r{=}4$/$16$ & $5$ ($1$ LoRA) \\
UltraFeedback ($3$B) & \texttt{Qwen2.5-3B} / \texttt{Skywork-8B} & $150\dots 1{,}000$ ($\times\,2$) & $250$ ($\times\,8$) & $k_0{=}8$ & $4{,}096\to 128$ unlab.\ $\Delta$-PCA ($\lambda{=}0.5$) & $5$ \\
MATH-500 Lv.\ $1$--$5$ ($7$B) & \texttt{Qwen2.5-7B-Instruct} & $100\dots 400$ ($\times\,2$) & $125$ ($25$/lv., $\times\,16$) & $k_0{=}14$ & $7{,}168\to 128$ unlab.\ $\Delta$-PCA ($\lambda{=}0.5$); LoRA $r{=}4$/$16$ & $5$ ($1$ LoRA) \\
UltraFeedback ($7$B) & \texttt{Qwen2.5-7B} / \texttt{Skywork-8B} & $100\dots 400$ ($\times\,2$) & $125$ ($\times\,8$) & $k_0{=}8$ & $7{,}168\to 128$ unlab.\ $\Delta$-PCA ($\lambda{=}0.5$) & $5$ \\
\bottomrule
\end{tabular}}
\end{table}

\Cref{tab:app-config} summarizes all experimental settings; LLM rollouts and LoRA training ran on an NVIDIA L4 GPU ($22$\,GB VRAM) with unquantized \texttt{bfloat16} backbones, while linear heads and synthetic simulations ran in \texttt{float64} via NumPy/SciPy.

\paragraph{1. Synthetic benchmarks ({\mdseries\texttt{experiments/run\_layer1\_synthetic.py}}).}
In \cref{fig:layer1}a, orthonormal directions $w^\star\perp w_{\mathrm{nuis}}$ in $\mathbb R^{16}$, $\tau_x\sim\mathrm{Unif}([0.15,1.25])$, $\mu_x=3.8(\tau_x-0.70)(1.15w^\star+1.05w_{\mathrm{nuis}})+\mathcal N(0,1.3^2 I_{16})$, $\phi(x,y)=\mu_x+\xi_{x,y}$ ($\xi_{x,y}\sim\mathcal N(0,I_{16})$), and $r^\star(x,y)=\one\{\langle w^\star,\xi_{x,y}\rangle\ge\tau_x\}$ ($p(x)=1-\Phi(\tau_x)\in[0.106,0.440]$); excess shortfall at $\gamma=0.15$ ($k=k_0=16$) subtracts the shared $3{,}000$-prompt test oracle failure ($0.008$), fitting Pointwise BCE, Unsymmetrized Concat, and Quotient UAP with $\lambda=10^{-3}$ (L-BFGS-B), Two-Label Paired with $\lambda=10^{-5}$, and a centered reweighted sigmoid KTO-style baseline with $5\times 10^{-3}\|w\|_2^2$ (BFGS). In \cref{fig:layer1}b, $400$ Monte Carlo trials across a $40$-point geometric grid $\zeta\in[4\times 10^{-4},1]$ compare block-sign majority estimators under $\Bin(n,\frac{1+\zeta}{2})$ hidden-tie coins vs.\ $\Bin(n,\zeta)$ revealed-strict counts ($d=16$; slopes fitted over the $7$ points $m\ge 256$), alongside the \cref{prop:erm-fail} partial-loss ERM simulation at $\zeta=0.20$ ($\star\mapsto 1$ excess $0\text{--}1$ risk $0.20$). In \cref{fig:layer1}c ($25{,}000$ slates per $k$, $\gamma=0.25$, $1\%$ hubs beating good/bad non-hubs with probabilities $0.92$/$0.95$, regular good-vs.-bad accuracy $0.985$, pointwise score $0.65r+1.15\one_{\mathrm{hub}}+\mathcal N(0,0.8^2)$), Truncated-$k_0$ Copeland uses $k_0=15$. Full trajectories appear in \cref{tab:app-synthetic}.

\begin{table}[t]
\centering
\caption{\textbf{Synthetic benchmark results} underlying \cref{fig:layer1} (all grid points from \texttt{experiments/layer1\_results.json}: $m\in[125,8{,}000]$ in~(a), $m\in[128,16{,}384]$ in~(b), and all $9$ slate sizes $k\in[2,64]$ in~(c)).}\label{tab:app-synthetic}
\footnotesize
\setlength{\tabcolsep}{2.0pt}
\renewcommand{\arraystretch}{1.03}
\resizebox{\linewidth}{!}{%
\begin{tabular}{@{}lccccccccc@{}}
\toprule
\multicolumn{10}{@{}l}{\textbf{(a) Excess Best-of-$16$ $\gamma$-shortfall ($\gamma=0.15$) under prompt confounding across budgets $m\in[125,8{,}000]$ ($16$ seeds, \cref{fig:layer1}a)}}\\
\midrule
Method & $m{=}125$ & $m{=}250$ & $m{=}500$ & $m{=}1{,}000$ & $m{=}2{,}000$ & $m{=}4{,}000$ & $m{=}8{,}000$ & & \\
\midrule
Pointwise BCE ORM & $0.344${\tiny$\pm.018$} & $0.248${\tiny$\pm.018$} & $0.207${\tiny$\pm.011$} & $0.175${\tiny$\pm.008$} & $0.152${\tiny$\pm.005$} & $0.144${\tiny$\pm.004$} & $0.142${\tiny$\pm.002$} & & \\
KTO-Baseline ORM & $0.371${\tiny$\pm.022$} & $0.276${\tiny$\pm.028$} & $0.219${\tiny$\pm.015$} & $0.173${\tiny$\pm.008$} & $0.149${\tiny$\pm.005$} & $0.137${\tiny$\pm.006$} & $0.134${\tiny$\pm.003$} & & \\
Unsym.\ Tie-Default & $0.223${\tiny$\pm.014$} & $0.186${\tiny$\pm.009$} & $0.161${\tiny$\pm.004$} & $0.161${\tiny$\pm.004$} & $0.158${\tiny$\pm.004$} & $0.158${\tiny$\pm.003$} & $0.154${\tiny$\pm.002$} & & \\
\textbf{Quotient UAP (Ours)} & \textbf{0.088}{\tiny$\pm.009$} & \textbf{0.054}{\tiny$\pm.007$} & \textbf{0.025}{\tiny$\pm.003$} & \textbf{0.012}{\tiny$\pm.001$} & \textbf{0.0050}{\tiny$\pm.0005$} & \textbf{0.0024}{\tiny$\pm.0002$} & \textbf{0.0011}{\tiny$\pm.0001$} & & \\
Oracle $2$-Label Slate & $0.034${\tiny$\pm.004$} & $0.022${\tiny$\pm.003$} & $0.006${\tiny$\pm.001$} & $0.003${\tiny$\pm.000$} & $0.0014${\tiny$\pm.0002$} & $0.0005${\tiny$\pm.0001$} & $0.0002${\tiny$\pm.0001$} & & \\
\midrule
\multicolumn{10}{@{}l}{\textbf{(b) Block-sign worst-case excess risk $\max_\zeta\widehat{\Exc}(\widehat f)$ across all $8$ budgets $m\in[128,16{,}384]$ ($d=16$, \cref{fig:layer1}b)}}\\
\midrule
Regime & $m{=}128$ & $m{=}256$ & $m{=}512$ & $m{=}1{,}024$ & $m{=}2{,}048$ & $m{=}4{,}096$ & $m{=}8{,}192$ & $m{=}16{,}384$ & \\
\midrule
Partial-Loss ERM ($\star{\mapsto}1$) & $0.2000$ & $0.2000$ & $0.2000$ & $0.2000$ & $0.2000$ & $0.2000$ & $0.2000$ & $0.2000$ & \\
Hidden ties ($1$-Bit, $-0.500$) & $0.0614$ & $0.0435$ & $0.0300$ & $0.0210$ & $0.0154$ & $0.0105$ & $0.0078$ & $0.0053$ & \\
Revealed ties (Slate, $-0.999$) & $0.0229$ & $0.0115$ & $0.0057$ & $0.0030$ & $0.0014$ & $0.0007$ & $0.0004$ & $0.0002$ & \\
\midrule
\multicolumn{10}{@{}l}{\textbf{(c) Best-of-$k$ $\gamma$-shortfall ($\gamma=0.25$) across all $9$ slate sizes $k\in[2,64]$ with $1\%$ deceptive hubs (\cref{fig:layer1}c)}}\\
\midrule
Selector & $k{=}2$ & $k{=}4$ & $k{=}8$ & $k{=}12$ & $k{=}16$ & $k{=}24$ & $k{=}32$ & $k{=}48$ & $k{=}64$ \\
\midrule
Uncalibrated Pointwise Argmax & $0.6724$ & $0.5956$ & $0.5211$ & $0.4822$ & $0.4564$ & $0.4338$ & $0.4063$ & $0.3828$ & $0.3651$ \\
Single-Elimination Knockout & $0.5780$ & $0.3474$ & $0.1711$ & $0.1298$ & $0.1305$ & $0.1619$ & $0.2013$ & $0.2663$ & $0.3381$ \\
Full-$k$ Copeland (untruncated) & $0.5780$ & $0.3481$ & $0.1580$ & $0.1119$ & $0.1158$ & $0.1539$ & $0.1995$ & $0.2888$ & $0.3872$ \\
\textbf{Truncated-$k_0$ Copeland ($k_0{=}15$)} & \textbf{0.5780} & \textbf{0.3481} & \textbf{0.1580} & \textbf{0.1119} & \textbf{0.1153} & \textbf{0.1132} & \textbf{0.1125} & \textbf{0.1135} & \textbf{0.1134} \\
Coverage floor $(1-\gamma)^k$ & $0.5625$ & $0.3164$ & $0.1001$ & $0.0317$ & $0.0100$ & $0.0010$ & $0.0001$ & $0.0000$ & $0.0000$ \\
\bottomrule
\end{tabular}}
\end{table}

\paragraph{2. LLM generation, projected difference features, and LoRA.}
Rollouts use $\text{temperature}=0.8$, $\text{top-}p=0.95$ (\texttt{max\_new\_tokens} $=256$ on $3$B GSM8K subsamples, $272$ on $7$B competition MATH training / stratified MATH-500 test, and $192$/$160$ on $3$B/$7$B UltraFeedback splits). Math verification extracts \texttt{\#\#\#\#} / \verb|\boxed{}| or final numeric answers ($10^{-4}\max\{1,|\text{gold}|\}$ numeric tolerance at $7$B). Pass@1 averages across all $16$ generated candidate slots, while empirical shortfall $\widehat{\Sh}_{0.20}$ masks test prompts whose $k$-slate empirical pass rate is $\ge 0.20$. Forward hooks concatenate $\ell_2$-normalized top-$4$-layer last-token states with $\ell_2$-normalized final-layer mean-pooled response states ($4{,}096$-d at $3$B, $7{,}168$-d at $7$B) and project all methods onto the top $d_{\mathrm{pca}}=128$ right singular vectors of the full training pool's uncentered unlabeled difference matrix $\phi_{\mathrm{raw}}(X_i,Y_i^{(2)})-\phi_{\mathrm{raw}}(X_i,Y_i^{(1)})$, fitting $\ell_2$-regularized ($\lambda=0.5$) Pointwise BCE (with intercept), KTO-Baseline, Unsymmetrized Concat / BT+Intercept, Quotient UAP \eqref{eq:uap-loss}, and Two-Label Paired RM (strict pairs; falling back to UAP if $<4$ strict pairs) via L-BFGS-B; $\pm$ reports $\mathrm{std}/\sqrt{5}$ across $5$ subsample seeds on fixed rollouts (deterministic at full math budget). Controlled difficulty-shift stress tests add $\alpha_{\mathrm{het}}(0.5-\hat p(x))w_{\mathrm{qual}}$ using empirical pass rate $\hat p(x)$ and strict-pair direction $w_{\mathrm{qual}}$ ($\alpha_{\mathrm{het}}=0$ in \cref{tab:llm-main} Panel~A; $\alpha_{\mathrm{het}}=0.28$ in scaling curves and \cref{tab:app-7b}b). Strongly regularized LoRA trains rank-$4$ adapters ($\alpha_{\mathrm{lora}}=32$ at $3$B, $\alpha_{\mathrm{lora}}=8$ at $7$B) on top-$4$-layer \texttt{q\_proj}/\texttt{v\_proj} with a zero-initialized linear head via AdamW ($1$ epoch, $\text{lr}=4\times 10^{-5}$, weight decay $0.10$, grad clip $0.5$, effective batch $8$); the weakly regularized comparison uses rank-$16$ ($\alpha_{\mathrm{lora}}=32$, $2$ epochs, $\text{lr}=2\times 10^{-4}$, weight decay $10^{-2}$, unzeroed head, top $6$ layers / clip $1.0$ at $3$B, top $4$ layers / clip $0.5$ at $7$B).

\paragraph{3. Simulated weak-feedback channels on UltraFeedback.}
Proxy reference scores $u^\star(x,y)$ from \texttt{Skywork-Reward-Llama-3.1-8B-v0.2} are evaluated via within-prompt $z$-scores $(u^\star(x,y)-\bar u^\star(x))/\bar\sigma_{\mathrm{test}}$ ($\bar\sigma_{\mathrm{test}}=2.96$ mean within-prompt test s.d.\ at $7$B; top-$38\%$ sample quantile defines positive indicators $r_1,r_2\in\{0,1\}$ and empirical top-quantile miss rate $\widehat{\Sh}_{0.20}$). Each learner receives one target per prompt: (i)~\emph{1-Bit Log} $A_i=\one\{u^\star(X_i,Y_i)\ge\theta(X_i)\}$ ($\theta$ centered at $0.85\bar u_i^\star+\mathcal N(0.5,2.2^2)$ with feature shift $0.18 w_{\mathrm{ora}}$ at $3$B, and $\bar u_i^\star+\mathcal N(0.4,2.2^2)$ with shift $0.025 w_{\mathrm{ora}}$ at $7$B, where $\bar u_i^\star$ and $w_{\mathrm{ora}}$ use both training rollouts to define the synthetic environment while supplying only $A_i$ to the learner); (ii)~\emph{Drifting Judge} $A_i=\sigma((1.6 u_{\mathrm{within},i}^\star+D_i)/T_i)$ ($D_i\sim\mathcal N(0,2.5^2)$ with shift $-0.28 D_i w_{\mathrm{ora}}$, $T_i\sim\mathrm{Unif}([0.6,1.2])$, continuous targets for BCE/UAP and $\Bern(A_i)$ for KTO); and (iii)~\emph{Biased Arena} $L_{\mathrm{raw}}\sim\Bern(0.50+0.24(r_2-r_1)-\omega)$ at $\omega=0.25$ ($0.50+0.22(r_2-r_1)-\omega$ without shift in \cref{fig:layer3}a, where non-zero-intercept Concat/BT+Int baselines evaluate both pair directions against zero-intercept flipped-display UAP, and \cref{fig:layer3}b sets strict accuracy $0.94$ with length tie-break $(1+\chi)/2$). Clean Two-Label Pair RM trains on pairs with $|u^\star(y_2)-u^\star(y_1)|>0.5$.

\subsection{Selected Multi-Seed Numerical Tables (\texorpdfstring{$3$B and $7$B LLMs}{3B and 7B LLMs})}

\begin{figure}[t]
\centering
\includegraphics[width=\linewidth]{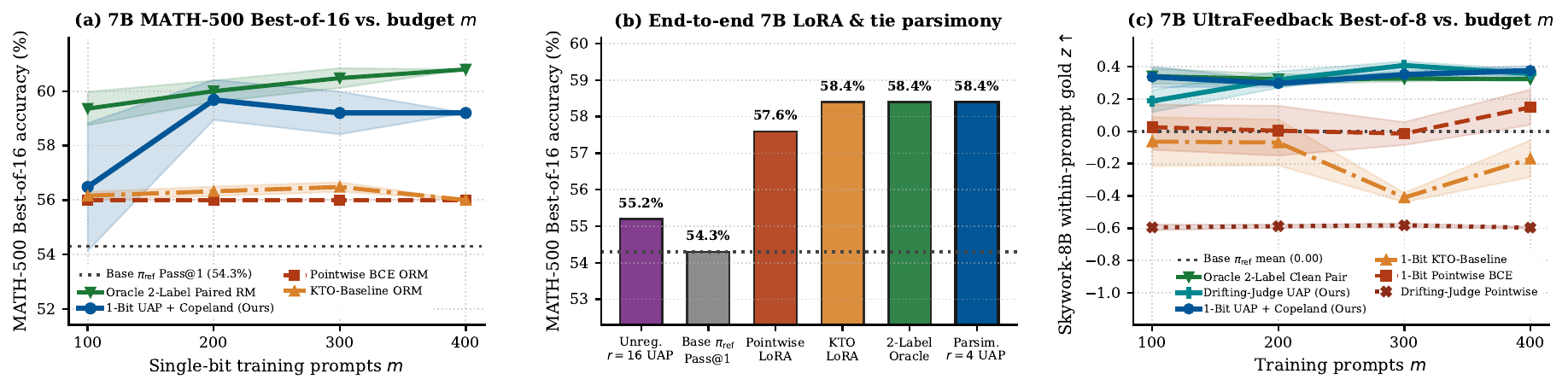}
\caption{\textbf{Cross-scale Best-of-$k$ evaluation with {\mdseries\texttt{Qwen2.5-7B-Instruct}}} (unquantized \texttt{bfloat16} backbone on NVIDIA L4). \textbf{(a)} Stratified competition \textbf{MATH-500} Best-of-$16$ accuracy vs.\ single-bit budget $m\in\{100,200,300,400\}$ ($\alpha_{\mathrm{het}}=0.28$, $k_0=14$, $5$ seeds). \textbf{(b)} Single-run end-to-end $7$B LoRA on raw MATH-500 text ($m=400$, $91.0\%$ training ties): weakly regularized rank-$16$ UAP attains $55.2\%$, whereas regularized rank-$4$ Quotient UAP reaches $58.4\%$, matching Two-Label Paired LoRA. \textbf{(c)} \textbf{UltraFeedback} Best-of-$8$ within-prompt proxy \texttt{Skywork-8B} gold $z\uparrow$ vs.\ $m$ ($5$ seeds).}
\label{fig:app-7b}
\end{figure}

\Cref{tab:app-gsm8k,tab:app-uf,tab:app-7b} and \cref{fig:app-7b} report the $3$B and $7$B trajectories underlying \cref{tab:llm-main,fig:layer2,fig:layer3} (bold highlights our Quotient UAP row). On competition MATH-500 (\cref{tab:app-7b}), \texttt{Qwen2.5-7B-Instruct} base Pass@1 spans $88.8\%$ on Level~$1$ down to $19.2\%$ on Level~$5$, producing $91.0\%$ unmarked training ties ($55.5\%$ both-correct, $35.5\%$ both-wrong, leaving $36$ strict pairs out of $400$). On unshifted projected features ($\alpha_{\mathrm{het}}=0.0$, \cref{tab:app-7b}c), Quotient UAP attains $59.2\%$ ($74/125$) vs.\ $56.8\%$ ($71/125$) for Pointwise BCE and $57.6\%$ ($72/125$) for KTO and stays invariant across $\alpha_{\mathrm{het}}\in[0.0,2.0]$, while in the separate $\alpha_{\mathrm{het}}=0.28$ stratified evaluation (\cref{tab:app-7b}b) Quotient UAP improves over Pointwise/KTO on Levels~$1$, $3$, and~$5$ ($92.0\%$, $68.0\%$, $24.0\%$ vs.\ $88.0\%$, $60.0\%$, $20.0\%$). On UltraFeedback at both $3$B (\cref{tab:app-uf}) and $7$B (\cref{tab:app-7b}d), soft-target Quotient UAP resists simulated judge drift ($+0.313$ at $3$B, $+0.356$ at $7$B, vs.\ $-0.584$ and $-0.596$ for Pointwise), and order-symmetrized UAP avoids the degradation of unsymmetrized arena baselines.

\begin{table}[t]
\centering
\caption{\textbf{GSM8K Best-of-$k$ numerical results} with \texttt{Qwen2.5-3B-Instruct} (Pass@1 $=77.35\%$, Oracle@16 $=96.80\%$; $5$ subsample seeds on fixed rollouts; bold denotes Quotient UAP). Parts~(a) and~(b) use $\alpha_{\mathrm{het}}=0.28$ ($k_0=14$, replicate $0$ in~(b) where $k=1$ evaluates the first candidate slot); Part~(c) sweeps $\alpha_{\mathrm{het}}\in[0.0,2.0]$ starting from unshifted projected features ($\alpha_{\mathrm{het}}=0.0$).}\label{tab:app-gsm8k}
\footnotesize
\setlength{\tabcolsep}{2.4pt}
\renewcommand{\arraystretch}{1.03}
\resizebox{\linewidth}{!}{%
\begin{tabular}{@{}lcccccc@{}}
\toprule
\multicolumn{7}{@{}l}{\textbf{(a) GSM8K Best-of-$16$ scaling under $\alpha_{\mathrm{het}}=0.28$ across budgets $m\in\{125,250,500,800\}$ (Acc $\%$ / $\widehat{\Sh}_{0.20}\downarrow$)}}\\
\midrule
Method & $m{=}125$ Acc & $m{=}250$ Acc & $m{=}500$ Acc & $m{=}800$ Acc & $m{=}500$ $\widehat{\Sh}_{0.20}$ & $m{=}800$ $\widehat{\Sh}_{0.20}$ \\
\midrule
Pointwise BCE ORM & $78.5${\tiny$\pm0.5$} & $78.1${\tiny$\pm0.2$} & $77.6${\tiny$\pm0.1$} & $77.6$ & $0.128${\tiny$\pm.001$} & $0.128$ \\
KTO-Baseline ORM & $72.4${\tiny$\pm0.4$} & $73.2${\tiny$\pm0.4$} & $72.0${\tiny$\pm0.1$} & $71.6$ & $0.169${\tiny$\pm.002$} & $0.172$ \\
\textbf{Quotient UAP + Copeland} & \textbf{78.1}{\tiny$\pm1.0$} & \textbf{77.9}{\tiny$\pm1.1$} & \textbf{79.6}{\tiny$\pm0.1$} & \textbf{80.8} & \textbf{0.099}{\tiny$\pm.002$} & \textbf{0.084} \\
Two-Label Paired RM & $77.1${\tiny$\pm1.0$} & $80.1${\tiny$\pm0.9$} & $81.2${\tiny$\pm0.4$} & $81.6$ & $0.088${\tiny$\pm.003$} & $0.088$ \\
\midrule
\multicolumn{7}{@{}l}{\textbf{(b) GSM8K accuracy ($\%$) vs.\ generated slate size $k\in\{1,2,4,8,12,16\}$ at $m=800$ (replicate $0$, $k_0=14$, $\alpha_{\mathrm{het}}=0.28$)}}\\
\midrule
Method & $k{=}1$ & $k{=}2$ & $k{=}4$ & $k{=}8$ & $k{=}12$ & $k{=}16$ \\
\midrule
Pointwise BCE ORM & $80.4$ & $79.2$ & $78.0$ & $77.6$ & $77.6$ & $77.6$ \\
KTO-Baseline ORM & $80.4$ & $80.4$ & $78.0$ & $72.4$ & $72.0$ & $71.6$ \\
\textbf{Quotient UAP + Copeland} & \textbf{80.4} & \textbf{78.8} & \textbf{76.8} & \textbf{78.8} & \textbf{80.4} & \textbf{80.8} \\
Two-Label Paired RM & $80.4$ & $78.8$ & $80.8$ & $78.4$ & $81.2$ & $81.6$ \\
\midrule
\multicolumn{7}{@{}l}{\textbf{(c) GSM8K Best-of-$16$ accuracy ($\%$) across prompt-difficulty shift $\alpha_{\mathrm{het}}\in[0.0,2.0]$ ($m=800$, \cref{fig:layer3}c)}}\\
\midrule
Method & $\alpha_{\mathrm{het}}{=}0.0$ & $\alpha_{\mathrm{het}}{=}0.25$ & $\alpha_{\mathrm{het}}{=}0.50$ & $\alpha_{\mathrm{het}}{=}1.00$ & $\alpha_{\mathrm{het}}{=}1.50$ & $\alpha_{\mathrm{het}}{=}2.00$ \\
\midrule
Pointwise BCE ORM & $81.6$ & $78.4$ & $74.0$ & $70.8$ & $70.0$ & $69.2$ \\
KTO-Baseline ORM & $78.0$ & $72.8$ & $70.8$ & $68.8$ & $69.6$ & $68.8$ \\
\textbf{Quotient UAP + Copeland} & \textbf{80.8} & \textbf{80.8} & \textbf{80.8} & \textbf{80.8} & \textbf{80.8} & \textbf{80.8} \\
Two-Label Paired RM & $81.6$ & $81.6$ & $81.6$ & $81.6$ & $81.6$ & $81.6$ \\
\bottomrule
\end{tabular}}
\end{table}

\begin{table}[t]
\centering
\caption{\textbf{UltraFeedback Best-of-$8$ numerical results} with \texttt{Qwen2.5-3B-Instruct} evaluated by within-prompt proxy \texttt{Skywork-Reward-8B} gold $z$-score (centered base mean $+0.000$, Oracle@8 $+1.425$, base length $134.2$ tokens; $5$ seeds; $\widehat{\Sh}_{0.20}$ is empirical top-quantile miss rate).}\label{tab:app-uf}
\footnotesize
\setlength{\tabcolsep}{2.2pt}
\renewcommand{\arraystretch}{1.03}
\resizebox{\linewidth}{!}{%
\begin{tabular}{@{}lcccccc@{}}
\toprule
\multicolumn{7}{@{}l}{\textbf{(a) UltraFeedback $3$B Best-of-$8$ scaling across budgets $m\in\{150,300,600,1{,}000\}$ and $\widehat{\Sh}_{0.20}$ at $m=1{,}000$}}\\
\midrule
Supervision \& Method & $m{=}150$ & $m{=}300$ & $m{=}600$ & $m{=}1{,}000$ & $\widehat{\Sh}_{0.20}$ ($1$k) & Fitting target \\
\midrule
1-Bit Pointwise BCE & $+0.192${\tiny$\pm.011$} & $+0.172${\tiny$\pm.014$} & $+0.149${\tiny$\pm.004$} & $+0.169${\tiny$\pm.008$} & $0.530$ & $1$ bit/prompt \\
1-Bit KTO-Baseline & $+0.248${\tiny$\pm.008$} & $+0.244${\tiny$\pm.012$} & $+0.226${\tiny$\pm.005$} & $+0.242${\tiny$\pm.009$} & $0.515$ & $1$ bit/prompt \\
\textbf{1-Bit Quotient UAP (Ours)} & \textbf{$+$0.304}{\tiny$\pm.020$} & \textbf{$+$0.291}{\tiny$\pm.028$} & \textbf{$+$0.297}{\tiny$\pm.019$} & \textbf{$+$0.307}{\tiny$\pm.019$} & \textbf{0.506} & $1$ bit + $1$ unlab. \\
Drifting-Judge Pointwise & $-0.585${\tiny$\pm.021$} & $-0.567${\tiny$\pm.010$} & $-0.575${\tiny$\pm.005$} & $-0.584${\tiny$\pm.006$} & $0.758$ & $1$ scalar/prompt \\
Drifting-Judge KTO & $-0.563${\tiny$\pm.008$} & $-0.563${\tiny$\pm.011$} & $-0.554${\tiny$\pm.007$} & $-0.571${\tiny$\pm.002$} & $0.755$ & $1$ scalar/prompt \\
\textbf{Drifting-Judge UAP (Ours)} & \textbf{$+$0.255}{\tiny$\pm.018$} & \textbf{$+$0.291}{\tiny$\pm.017$} & \textbf{$+$0.319}{\tiny$\pm.031$} & \textbf{$+$0.313}{\tiny$\pm.020$} & \textbf{0.480} & $1$ scalar + $1$ unlab. \\
Arena Unsym.\ Concat ($\omega{=}0.25$) & $-0.092${\tiny$\pm.000$} & $-0.092${\tiny$\pm.000$} & $-0.092${\tiny$\pm.000$} & $-0.092${\tiny$\pm.000$} & $0.636$ & $1$ biased pair \\
Arena Unsym.\ BT+Int ($\omega{=}0.25$) & $-0.092${\tiny$\pm.000$} & $-0.092${\tiny$\pm.000$} & $-0.092${\tiny$\pm.000$} & $-0.092${\tiny$\pm.000$} & $0.636$ & $1$ biased pair \\
\textbf{Arena Sym.\ UAP ($\omega{=}0.25$, Ours)} & \textbf{$+$0.151}{\tiny$\pm.113$} & \textbf{$+$0.104}{\tiny$\pm.086$} & \textbf{$+$0.186}{\tiny$\pm.052$} & \textbf{$+$0.246}{\tiny$\pm.080$} & \textbf{0.500} & $1$ flipped pair \\
Clean Two-Label Pair RM & $+0.332${\tiny$\pm.032$} & $+0.320${\tiny$\pm.020$} & $+0.338${\tiny$\pm.013$} & $+0.318$ & $0.464$ & $2$ clean labels \\
\midrule
\multicolumn{7}{@{}l}{\textbf{(b) Slot-$1$ position-bias sweep $\omega\in[0.00,0.28]$ at $m=1{,}000$ (\cref{fig:layer3}a)}}\\
\midrule
Comparator & $\omega{=}0.00$ & $\omega{=}0.06$ & $\omega{=}0.12$ & $\omega{=}0.18$ & $\omega{=}0.23$ & $\omega{=}0.28$ \\
\midrule
Unsymmetrized Concat Pair RM & $-0.059${\tiny$\pm.029$} & $-0.092${\tiny$\pm.000$} & $-0.092${\tiny$\pm.000$} & $-0.092${\tiny$\pm.000$} & $-0.092${\tiny$\pm.000$} & $-0.092${\tiny$\pm.000$} \\
Unsymmetrized BT + Intercept & $-0.056${\tiny$\pm.024$} & $-0.092${\tiny$\pm.000$} & $-0.092${\tiny$\pm.000$} & $-0.092${\tiny$\pm.000$} & $-0.092${\tiny$\pm.000$} & $-0.092${\tiny$\pm.000$} \\
\textbf{Order-Symmetrized UAP (Ours)} & \textbf{$+$0.311}{\tiny$\pm.009$} & \textbf{$+$0.291}{\tiny$\pm.020$} & \textbf{$+$0.313}{\tiny$\pm.029$} & \textbf{$+$0.272}{\tiny$\pm.039$} & \textbf{$+$0.347}{\tiny$\pm.030$} & \textbf{$+$0.285}{\tiny$\pm.031$} \\
\midrule
\multicolumn{7}{@{}l}{\textbf{(c) Verbosity tie-breaking sweep $\chi\in[0.00,1.00]$ at $m=1{,}000$ (\cref{fig:layer3}b: Proxy Gold $z$ / Selected Tokens)}}\\
\midrule
Method & $\chi{=}0.00$ & $\chi{=}0.25$ & $\chi{=}0.50$ & $\chi{=}0.75$ & $\chi{=}1.00$ & $\Delta$ Tokens \\
\midrule
Verbosity-tie pairwise (sym.) & $+0.330$ / $131.3$ & $+0.344$ / $133.4$ & $+0.332$ / $134.7$ & $+0.283$ / $138.0$ & $+0.084$ / $142.0$ & $+10.8$ tok \\
\textbf{1-Bit Quotient UAP (Ours)} & \textbf{$+$0.363} / \textbf{132.2} & \textbf{$+$0.363} / \textbf{132.2} & \textbf{$+$0.363} / \textbf{132.2} & \textbf{$+$0.363} / \textbf{132.2} & \textbf{$+$0.363} / \textbf{132.2} & \textbf{$+$0.0} tok \\
\bottomrule
\end{tabular}}
\end{table}

\begin{table}[!ht]
\centering
\caption{\textbf{Numerical results with {\mdseries\texttt{Qwen2.5-7B-Instruct}} on competition MATH-500 Best-of-$16$ and UltraFeedback Best-of-$8$} ($5$ subsample seeds on fixed rollouts; $91.0\%$ natural training ties on MATH: $55.5\%$ both-correct, $35.5\%$ both-wrong; UltraFeedback Oracle@8 within-prompt $z=+1.478$; an exploratory single-seed $\lambda=10^{-4}$ linear UAP fit directly in ambient $7{,}168$-d space under an unshifted threshold protocol attains $z=+0.569$).}\label{tab:app-7b}
\footnotesize
\setlength{\tabcolsep}{2.2pt}
\renewcommand{\arraystretch}{1.03}
\resizebox{\linewidth}{!}{%
\begin{tabular}{@{}lcccccc@{}}
\toprule
\multicolumn{7}{@{}l}{\textbf{(a) MATH-500 Best-of-$16$ scaling ($\alpha_{\mathrm{het}}=0.28$, $m\in\{100,200,300,400\}$) and raw-text $7$B LoRA ($54.3\%$ Pass@1, $74.4\%$ Oracle@16)}}\\
\midrule
Method (\texttt{Qwen2.5-7B-Instruct}) & $m{=}100$ Acc & $m{=}200$ Acc & $m{=}300$ Acc & $m{=}400$ Acc & $m{=}400$ $\widehat{\Sh}_{0.20}$ & $7$B LoRA ($r{=}4$ / $r{=}16$) \\
\midrule
Pointwise BCE ORM & $56.0${\tiny$\pm0.0$} & $56.0${\tiny$\pm0.0$} & $56.0${\tiny$\pm0.0$} & $56.0$ & $0.088$ & $57.6\%$ ($\widehat{\Sh}{=}0.064$) \\
KTO-Baseline ORM & $56.2${\tiny$\pm0.1$} & $56.3${\tiny$\pm0.2$} & $56.5${\tiny$\pm0.2$} & $56.0$ & $0.088$ & $58.4\%$ ($\widehat{\Sh}{=}0.064$) \\
\textbf{Quotient UAP + Copeland (Ours)} & \textbf{56.5}{\tiny$\pm2.3$} & \textbf{59.7}{\tiny$\pm0.7$} & \textbf{59.2}{\tiny$\pm0.8$} & \textbf{59.2} & \textbf{0.064} & \textbf{58.4\%} ($\widehat{\Sh}{=}0.064$) / $55.2\%$ \\
Two-Label Paired RM & $59.4${\tiny$\pm0.6$} & $60.0${\tiny$\pm0.4$} & $60.5${\tiny$\pm0.4$} & $60.8$ & $0.040$ & $58.4\%$ ($\widehat{\Sh}{=}0.064$) \\
\midrule
\multicolumn{7}{@{}l}{\textbf{(b) MATH-500 Best-of-$16$ accuracy ($\%$) stratified by competition difficulty Level~$1$--Level~$5$ ($\alpha_{\mathrm{het}}=0.28$, $m=400$)}}\\
\midrule
Selector / Tier ($25$ prompts each) & Level~$1$ & Level~$2$ & Level~$3$ & Level~$4$ & Level~$5$ & Overall ($125$) \\
\midrule
Base policy $\pref$ (Pass@1) & $88.8$ & $70.8$ & $57.8$ & $35.0$ & $19.2$ & $54.3$ \\
Pointwise BCE / KTO-Baseline & $88.0$ & $76.0$ & $60.0$ & $36.0$ & $20.0$ & $56.0$ \\
\textbf{Quotient UAP + Copeland (Ours)} & \textbf{92.0} & \textbf{76.0} & \textbf{68.0} & \textbf{36.0} & \textbf{24.0} & \textbf{59.2} \\
Two-Label Paired RM & $92.0$ & $80.0$ & $60.0$ & $44.0$ & $28.0$ & $60.8$ \\
Oracle Pass@16 ceiling & $92.0$ & $96.0$ & $76.0$ & $56.0$ & $52.0$ & $74.4$ \\
\midrule
\multicolumn{7}{@{}l}{\textbf{(c) MATH-500 Best-of-$16$ accuracy ($\%$) across prompt-difficulty shift $\alpha_{\mathrm{het}}\in[0.0,2.0]$ ($m=400$; $\alpha_{\mathrm{het}}=0.0$ in \cref{tab:llm-main})}}\\
\midrule
Method & $\alpha_{\mathrm{het}}{=}0.0$ & $\alpha_{\mathrm{het}}{=}0.25$ & $\alpha_{\mathrm{het}}{=}0.50$ & $\alpha_{\mathrm{het}}{=}1.00$ & $\alpha_{\mathrm{het}}{=}1.50$ & $\alpha_{\mathrm{het}}{=}2.00$ \\
\midrule
Pointwise BCE ORM & $56.8$ & $56.0$ & $56.0$ & $45.6$ & $45.6$ & $44.8$ \\
KTO-Baseline ORM & $57.6$ & $56.8$ & $56.8$ & $46.4$ & $45.6$ & $44.0$ \\
\textbf{Quotient UAP + Copeland (Ours)} & \textbf{59.2} & \textbf{59.2} & \textbf{59.2} & \textbf{59.2} & \textbf{59.2} & \textbf{59.2} \\
Two-Label Paired RM & $60.8$ & $60.8$ & $60.8$ & $60.8$ & $60.8$ & $60.8$ \\
\midrule
\multicolumn{7}{@{}l}{\textbf{(d) UltraFeedback $7$B Best-of-$8$ proxy {\mdseries\texttt{Skywork-8B}} within-prompt gold $z\uparrow$ across budgets $m\in\{100,200,300,400\}$}}\\
\midrule
Supervision \& Method & $m{=}100$ & $m{=}200$ & $m{=}300$ & $m{=}400$ & $\widehat{\Sh}_{0.20}$ ($400$) & Fitting target \\
\midrule
1-Bit Pointwise BCE & $+0.025${\tiny$\pm.140$} & $+0.003${\tiny$\pm.154$} & $-0.014${\tiny$\pm.071$} & $+0.148${\tiny$\pm.110$} & $0.549$ & $1$ bit/prompt \\
1-Bit KTO-Baseline & $-0.064${\tiny$\pm.151$} & $-0.070${\tiny$\pm.141$} & $-0.410${\tiny$\pm.029$} & $-0.170${\tiny$\pm.115$} & $0.634$ & $1$ bit/prompt \\
\textbf{1-Bit Quotient UAP (Ours)} & \textbf{$+$0.337}{\tiny$\pm.064$} & \textbf{$+$0.295}{\tiny$\pm.019$} & \textbf{$+$0.351}{\tiny$\pm.021$} & \textbf{$+$0.375}{\tiny$\pm.030$} & \textbf{0.453} & $1$ bit + $1$ unlab. \\
Drifting-Judge Pointwise & $-0.595${\tiny$\pm.018$} & $-0.587${\tiny$\pm.010$} & $-0.582${\tiny$\pm.011$} & $-0.596${\tiny$\pm.006$} & $0.728$ & $1$ scalar/prompt \\
Drifting-Judge KTO & $-0.574${\tiny$\pm.021$} & $-0.578${\tiny$\pm.008$} & $-0.577${\tiny$\pm.011$} & $-0.577${\tiny$\pm.009$} & $0.718$ & $1$ scalar/prompt \\
\textbf{Drifting-Judge UAP (Ours)} & \textbf{$+$0.187}{\tiny$\pm.069$} & \textbf{$+$0.319}{\tiny$\pm.051$} & \textbf{$+$0.407}{\tiny$\pm.025$} & \textbf{$+$0.356}{\tiny$\pm.024$} & \textbf{0.462} & $1$ scalar + $1$ unlab. \\
Arena Unsym.\ Concat / BT+Int ($\omega{=}0.25$) & $+0.049${\tiny$\pm.000$} & $+0.049${\tiny$\pm.000$} & $+0.049${\tiny$\pm.000$} & $+0.049${\tiny$\pm.000$} & $0.512$ & $1$ biased pair \\
\textbf{Arena Sym.\ UAP ($\omega{=}0.25$, Ours)} & \textbf{$+$0.296}{\tiny$\pm.045$} & \textbf{$+$0.260}{\tiny$\pm.028$} & \textbf{$+$0.215}{\tiny$\pm.070$} & \textbf{$+$0.347}{\tiny$\pm.030$} & \textbf{0.494} & $1$ flipped pair \\
Clean Two-Label Pair RM & $+0.340${\tiny$\pm.048$} & $+0.322${\tiny$\pm.030$} & $+0.325${\tiny$\pm.019$} & $+0.322$ & $0.464$ & $2$ clean labels \\
\bottomrule
\end{tabular}}
\end{table}

\paragraph{Reproducibility summary.}
All synthetic benchmarks in \cref{fig:layer1,tab:app-synthetic} are deterministically reproducible on CPU via \path{experiments/run_layer1_synthetic.py} (saved in \path{experiments/layer1_results.json}), and all $3$B/$7$B LLM evaluations in \cref{tab:llm-main,fig:layer2,fig:layer3,fig:app-7b,tab:app-gsm8k,tab:app-uf,tab:app-7b} correspond directly to \path{experiments/quotient_alignment_colab_results.json} and \path{experiments/quotient_7b_colab_results.json}.

\end{document}